\documentclass[11pt]{article}

\usepackage[preprint]{acl}

\usepackage{times}
\usepackage{latexsym}
\usepackage{tcolorbox}
\tcbuselibrary{listings,breakable}
\usepackage{fancyvrb}
\usepackage{fvextra}
\usepackage{cuted}
\usepackage{times}
\usepackage[T1]{fontenc}

\usepackage[utf8]{inputenc}

\usepackage{microtype}

\usepackage{inconsolata}

\usepackage{graphicx}

\usepackage{microtype}
\usepackage{graphicx}
\usepackage{subcaption}
\usepackage{booktabs} 
\usepackage{hyperref}

\usepackage{amsmath}
\usepackage{amssymb}
\usepackage{mathtools}
\usepackage{amsthm}
\usepackage{enumitem}
\usepackage{xcolor}
\usepackage{colortbl}
\usepackage[capitalize,noabbrev]{cleveref}
\usepackage{listings}
\usepackage{verbatim}
\usepackage{tcolorbox}
\tcbuselibrary{listings,breakable}
\usepackage{multirow}
\theoremstyle{plain}

\theoremstyle{definition}

\theoremstyle{remark}

\usepackage[textsize=tiny]{todonotes}
\newcommand{\ours}{RECAST}
\DeclareRobustCommand{\revision}[1]{{\hypersetup{linkcolor=black}\textcolor{black}{#1}}}

\title{RECAST: Context-Aware Forecast Revision via Large Language Models}

\author{
  \textbf{Xiyuan Zhang}\thanks{Equal contribution.},\quad
  \textbf{Boran Han}\footnotemark[1],\quad
  \textbf{Zhen Han},\quad
  \textbf{Abdul Fatir Ansari}, \\
  \textbf{Andreas Auer},\quad
  \textbf{Rui Wang},\quad
  \textbf{Mononito Goswami},\quad
  \textbf{Alexander Zhang}, \\
  \textbf{Hao Wang},\quad
  \textbf{Michael Bohlke-Schneider},\quad
  \textbf{Bernie Wang} \\[0.5em]
  Amazon}

\begin{document}
\maketitle
\begin{abstract}
Multimodal time series forecasting requires jointly reasoning over numerical history and textual context. Existing time series foundation models (TSFMs) provide numerical precision but ignore text, while large language models (LLMs) understand context but struggle with numerical accuracy. We conduct a systematic analysis of how LLMs should augment TSFMs, by comparing direct LLM and TSFM forecasting against three augmentation paradigms: TSFM Selection, Code Generation, and Direct Revision. Our analysis reveals four key findings: (1) TSFM anchoring makes LLM forecasting robust; (2) Context informativeness, not TSFM backbone choice, determines the value of LLM augmentation; (3) \revision{Among the tested LLMs, newer versions generally achieve higher ELO}, with Direct Revision showing the most robust performance; and (4) Reinforcement learning improves small open-source models but does not close the frontier gap. These findings motivate \ours{}, a simple yet effective framework where an LLM directly revises TSFM predictions given textual context. Without task-specific training, \ours{} achieves state-of-the-art performance on Context is Key, WhatIfTSF, and MMTS benchmarks, demonstrating that the right collaboration interface between TSFMs and LLMs enables effective multimodal forecasting without specialized architectures or training.
\end{abstract}

\begin{figure*}[t]
\centering
\includegraphics[width=\textwidth]{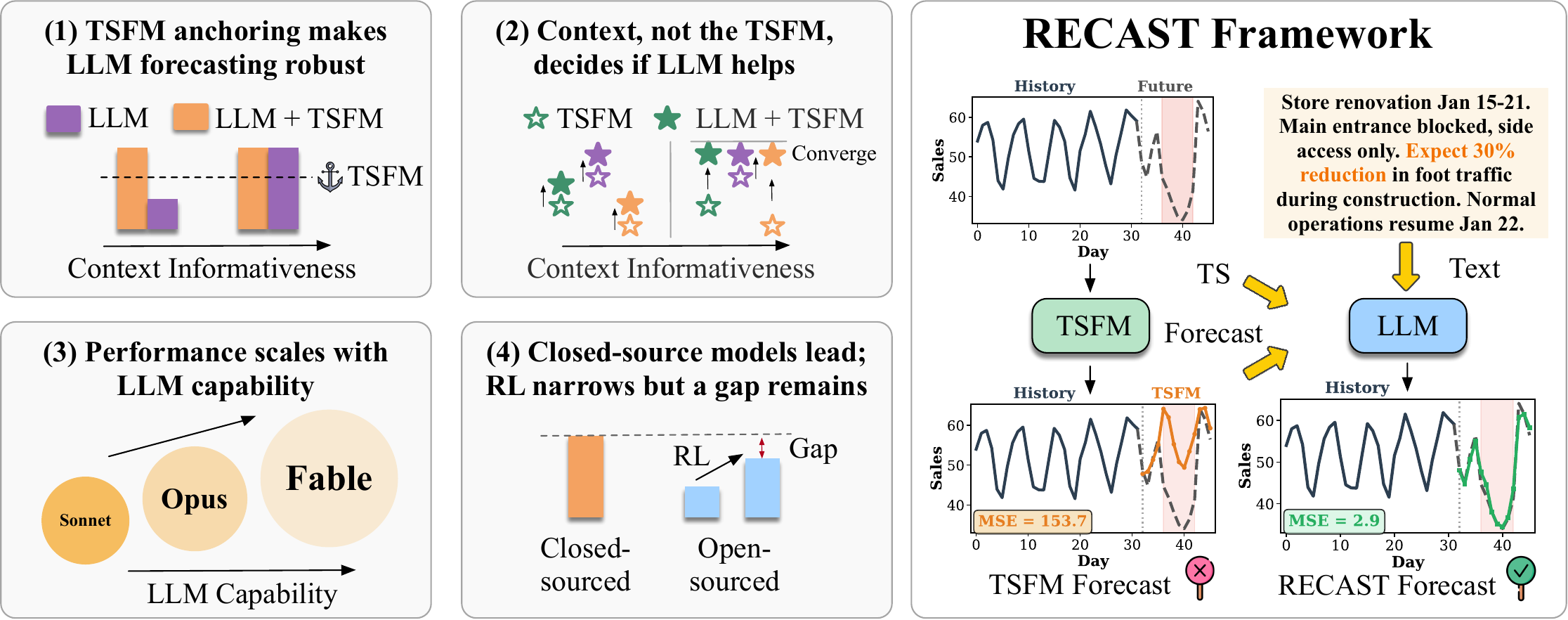}
\caption{Left: Overview of our four findings on LLM-TSFM collaboration. Right: The \ours{} framework, which takes time series history, a base TSFM forecast, and textual context as input to an LLM, producing a revised forecast that incorporates contextual signals while preserving numerical grounding.}
\label{fig:finding}
\end{figure*}

\section{Introduction}
Multimodal time series forecasting predicts future values by jointly reasoning over numerical history and auxiliary text information. For example, in finance, analyst reports carry signals beyond historical prices; in healthcare, clinical notes inform predictions of vital sign trajectories; in energy and retail, event calendars explain demand spikes invisible to numerical models. Dedicated benchmarks~\citep{williams2025contextkeybenchmarkforecasting, jang2026if, zhang2025does} show that textual context is often important for accurate prediction, yet existing methods fall short in at least one aspect. Time series foundation models~\citep{ansari2025chronos, liu2025moirai, das2023decoder, cohen2024toto} achieve strong zero-shot accuracy but are restricted to numerical inputs. Multimodal methods that fuse text with temporal representations~\citep{jin2023time} often require dataset-specific fine-tuning and lack zero-shot generalization. Direct LLM forecasting~\citep{gruver2024largelanguagemodelszeroshot} enables zero-shot inference but suffers from poor numerical precision. Given that TSFMs excel at numerical prediction while LLMs excel at language understanding and both can operate under zero-shot settings, a natural question arises: \emph{how should these complementary systems collaborate for multimodal forecasting?}

We study this question through a comprehensive comparison of direct LLM and TSFM forecasting against three augmentation paradigms (TSFM Selection, Code Generation, and Direct Revision) across three multimodal benchmarks. Our experiments show that (1) LLM forecasting becomes robust only when anchored on TSFM predictions. Without this anchor, LLMs produce unreliable forecasts, especially when context is uninformative. (2) The benefit of LLM augmentation depends on context informativeness rather than on the choice of backbone TSFM. (3) \revision{Among the tested LLMs, newer versions generally achieve higher ELO}, with Direct Revision showing the most robust performance among the three paradigms. (4) Reinforcement learning improves small open-source models but does not close the gap between closed-source frontier models.

Motivated by these findings, we propose RECAST, a simple yet effective framework where an LLM directly revises TSFM predictions given textual context. RECAST requires no task-specific training or architectural modifications. It prompts the LLM with the time series statistics, base TSFM forecast, and context, then revises the base forecast to output the final prediction. Despite its simplicity, RECAST achieves \revision{consistently better} performance on three multimodal forecasting benchmarks (Context is Key, WhatIfTSF, and MMTS), compared to both standalone TSFMs, LLMs and other alternative paradigms in a zero-shot fashion. Our contributions are as follows.
\begin{itemize}[nosep,leftmargin=4mm]
\item We conduct \revision{a systematic study} of LLM-TSFM collaboration for multimodal time series forecasting, comparing three integration paradigms across three benchmarks.
\item We establish key findings that (1) TSFM anchoring makes LLM forecasting more robust; (2) augmentation value depends on context informativeness; (3) \revision{among the tested LLMs, newer versions generally achieve higher ELO,} with Direct Revision showing the most robust performance, and (4) a closed/open-source gap persists after RL.
\item We propose \ours{}, a revision-based framework achieving state-of-the-art results on three benchmarks without task-specific training.
\end{itemize}

\section{\textcolor{black}{Related Work}}
\paragraph{Time Series Foundation Models.}
Recent works pretrain large models on diverse time series corpora for zero-shot forecasting. Chronos~\cite{ansari2024chronos} tokenizes values into discrete bins, and Chronos-2~\cite{ansari2025chronos}, Moirai~\cite{liu2025moirai} and TimesFM~\cite{das2023decoder} use patch-based architectures. Toto~\cite{cohen2024toto} is optimized for observability time series, and TabPFN-TS~\cite{hoo2025tables} leverages in-context learning from tabular foundation models. These models achieve strong accuracy without task-specific fine-tuning, yet their input interface is purely numerical, making it difficult to condition on textual context.

\paragraph{Multimodal Time Series Forecasting.}
Existing approaches fall into two paradigms~\citep{liu2025towards}. \emph{Alignment-based methods} fuse time series and text through shared latent spaces~\citep{jia2024gpt4mts, devlin2019bertpretrainingdeepbidirectional, jin2023time, liu2024unitime, pan2024textbfs2ipllmsemanticspaceinformed, liu2024time, liu2024timecma, huang2024leret, kim2024multi, liu2024autotimes, sun2023test, zhong2025time, zhou2023one}, but they usually require dataset-specific fine-tuning and cannot generalize zero-shot. There are recent works on multimodal time series foundation models trained on paired time series and text corpora, such as Aurora~\cite{wu2025aurora} and Migas~\cite{synthefy2026migas15}, but as we show in the Experiment section, they do not consistently outperform strong unimodal TSFMs.
\emph{Prompting-based methods} format time series as text and rely on LLM reasoning~\citep{xue2023promptcast, gruver2024largelanguagemodelszeroshot, requeima2024llm, williams2025contextkeybenchmarkforecasting}, enabling zero-shot generalization but suffering from poor numerical precision. \ours \ combines the strengths of both. It lets a pretrained TSFM handle numerical forecasting and an LLM revise the output based on contextual understanding, combining zero-shot generalization with numerical accuracy.

\begin{figure*}[t]
\centering
\includegraphics[width=\textwidth]{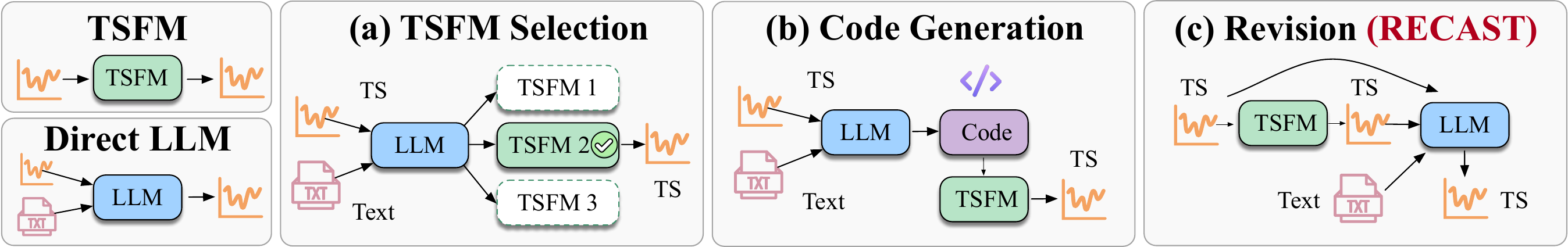}
\caption{TSFM Forecasting, Direct LLM Forecasting, and three TSFM-LLM collaboration paradigms. (a) \textbf{TSFM Selection} routes each sample to the best forecaster. (b) \textbf{Code Generation} writes forecasting code executed to change inputs or outputs of TSFM. (c) \textbf{Direct Revision} (\ours{}) directly refines a TSFM forecast using context.}
\label{fig:paradigm}
\end{figure*}

\begin{table*}[t]
\centering
\caption{Comparison of five forecasting paradigms. ELO ratings are calibrated so that TSFM Forecasting equals 1000. Best results in \textbf{bold} and second best in \underline{underline}. Direct Revision shows the most robust performance.}
\label{tab:finding1}
\resizebox{\textwidth}{!}{
\begin{tabular}{lccccccccccccccc}
\toprule
& \multicolumn{5}{c}{\textbf{CiK}} & \multicolumn{5}{c}{\textbf{WhatIfTSF}} & \multicolumn{5}{c}{\textbf{MMTS}} \\
\cmidrule(lr){2-6} \cmidrule(lr){7-11} \cmidrule(lr){12-16}
\textbf{Method} & ELO & Rank & Win Rate & MSE & MAE & ELO & Rank & Win Rate & MSE & MAE & ELO & Rank & Win Rate & MSE & MAE \\
\midrule
TSFM Forecasting & 1000.0 & 4.22 & 0.356 & 49833 & 43.89 & 1000.0 & 3.65 & 0.469 & 10.66 & 1.617 & 1000.0 & 3.09 & 0.582 & 2.259 &
\underline{0.595} \\
Direct LLM & \underline{1228.7} & \underline{2.54} & \underline{0.693} & \underline{5073} & \textbf{15.55} & 1060.2 & 3.15 &
0.569 & \textbf{6.021} & \underline{1.226} & 901.1 & 3.89 & 0.423 & 2.317 & 0.643 \\
TSFM Selection & 981.5 & 4.35 & 0.330 & 51689 & 46.44 & 986.4 & 3.77 & 0.447 & 11.86 & 1.750 & 989.2 & 3.17 & 0.565 & 2.282 & 0.599 \\
Code Generation & 1212.9 & 2.65 & 0.670 & 43466 & 25.80 & \underline{1074.5} & \underline{3.04} & \underline{0.593} & 9.808 & 1.443 & \underline{1003.7} & \underline{3.06} & \underline{0.588} &
\underline{2.242} & \textbf{0.594} \\
Direct Revision & \textbf{1233.5} & \textbf{2.50} & \textbf{0.699} & \textbf{4699} & \underline{16.85} & \textbf{1091.7} & \textbf{2.90} & \textbf{0.620} &
\underline{6.058} & \textbf{1.218} & \textbf{1022.5} & \textbf{2.91} & \textbf{0.618} & \textbf{2.236} & 0.598 \\
\bottomrule
\end{tabular}
}
\end{table*}

\section{Empirical Study}
\subsection{Problem Formulation}\label{sec:formulation}

Let $\mathbf{x}_{1:T} = (x_1, \ldots, x_T) \in \mathbb{R}^{T \times d}$ denote a historical multivariate time series with $d$ variates, $c \in \mathcal{V}^*$ denote associated textual context (e.g., news articles, clinical notes, event descriptions), and $H$ denote the prediction horizon. Our goal is to produce forecasts $\hat{\mathbf{x}}_{T+1:T+H} \in \mathbb{R}^{H \times d}$ that leverage both numerical patterns and contextual signals. We next formulate TSFM Forecasting, Direct LLM Forecasting, and three augmentation paradigms.

\paragraph{TSFM Forecasting.} The TSFM predicts future values from numerical history alone:
\begin{equation}
\hat{\mathbf{x}}_{T+1:T+H} = \mathcal{F}(\mathbf{x}_{1:T})
\end{equation}
This approach provides strong numerical precision but cannot incorporate textual context.
  
\paragraph{Direct LLM Forecasting.} The LLM directly predicts future values from historical observations, context, and a statistical profile $s = \textsc{Stats}(\mathbf{x}_{1:T})$:
\begin{equation}
  \hat{\mathbf{x}}_{T+1:T+H} = \textsc{LLM}(\mathbf{x}_{1:T}, c, s)
\end{equation}
This approach leverages the LLM's language understanding but relies entirely on the LLM for numerical prediction.

\paragraph{TSFM Selection.} The LLM selects a forecaster $\mathcal{F}_k$ from a pool of time series foundation models $\mathcal{F}_1, \ldots, \mathcal{F}_K$ based on the context:
\begin{equation}
  k = \textsc{LLM}(\mathbf{x}_{1:T}, c, s), \quad \hat{\mathbf{x}}_{T+1:T+H} = \mathcal{F}_k(\mathbf{x}_{1:T})
\end{equation}
This approach assumes the LLM can identify which TSFM is best suited for the given context.

\paragraph{Code Generation.} The LLM generates an executable program $p$ that transforms the input or output of the base TSFM forecaster:
\begin{equation}
  \begin{aligned}
      p &= \textsc{LLM}(\mathbf{x}_{1:T}, s, c) \\
      \hat{\mathbf{x}}_{T+1:T+H} &= \textsc{Exec}(p, \mathbf{x}_{1:T}, c, \mathcal{F})
  \end{aligned}
\end{equation}
The program $p$ may construct additional covariates from context as inputs, or apply post-processing transformations to $\mathcal{F}$'s output.

\paragraph{Direct Revision.} The LLM directly revises the TSFM's forecast given the textual context:
\begin{equation}
  \hat{\mathbf{x}}_{T+1:T+H} = \textsc{LLM}(\mathcal{F}(\mathbf{x}_{1:T}), \mathbf{x}_{1:T}, s, c)
\end{equation}
This approach anchors on the TSFM's numerical predictions while allowing the LLM to adjust values based on contextual understanding.

All paradigms except Direct LLM Forecasting incorporate a pretrained TSFM $\mathcal{F}$. We systematically compare these paradigms as follows.

\begin{figure*}[t]
\centering
\includegraphics[width=\textwidth]{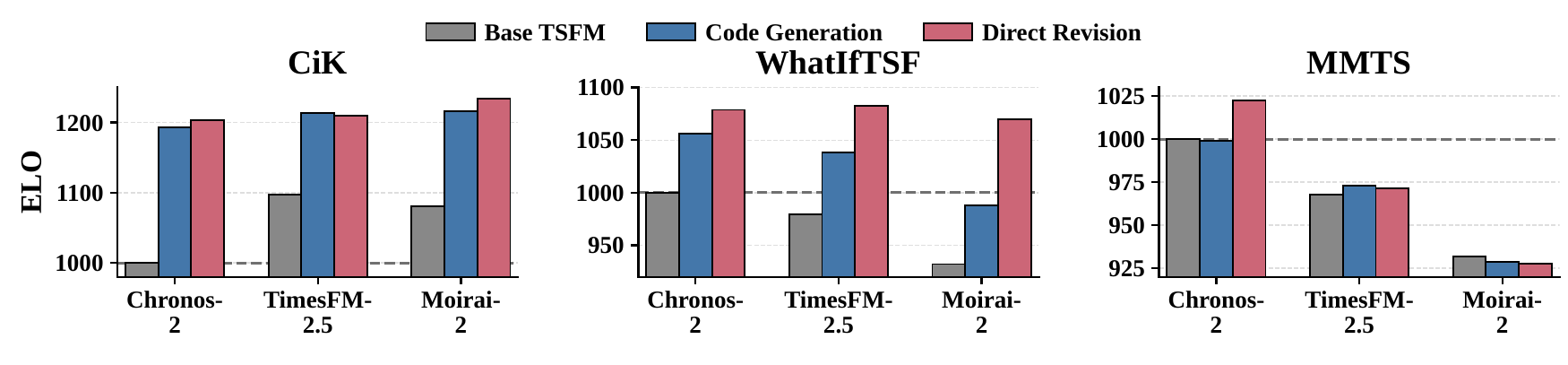}
\caption{ELO for three TSFM backbones and their LLM-augmented variants, shown as grouped vertical bars. 
On the context-rich benchmarks (CiK, WhatIfTSF), every backbone improves substantially, the spread among backbones narrows with LLM augmentation, and the best augmented variant is not built on the strongest base forecaster. On MMTS, augmentation changes moderately and the backbone ordering is preserved.}
\label{fig:finding2}
\end{figure*}

\subsection{Experiment Settings}\label{sec:setup}

\noindent \textbf{Datasets.} We evaluate on three multimodal time series forecasting benchmarks that pair numerical time series with textual context: \textbf{CiK}~\citep{williams2025contextkeybenchmarkforecasting}, \textbf{WhatIfTSF}~\cite{jang2026if} and \textbf{MMTS}~\cite{zhang2025does}. We detail dataset statistics in Appendix~\ref{app:data}. CiK and WhatIfTSF provide context with more explicit dates, quantities and event descriptions in more controlled settings. MMTS pairs time series with real-world text such as news articles and weather reports, which is noisier and less directly tied to forecast targets. 

\noindent \textbf{Metrics.} We report aggregated error metrics, \textbf{MSE} and \textbf{MAE}, averaged across all samples. 
To mitigate LLM generation randomness, we run each LLM-based method three times per sample and report the mean of the three per-run errors. Since extreme values on a few samples can dominate averaged errors, we additionally report three ranking-based metrics computed from pairwise per-sample comparisons: \textbf{ELO} rating~\cite{erickson2026tabarena}, calibrated such that Chronos-2 equals 1000; \textbf{Rank}, the average rank
of each method across samples (lower is better); and \textbf{Win Rate}, the fraction of pairwise comparisons won against all
competing methods. Note that ELO, rank, and win rate depend on the competitor pool. Because different tables include different methods, their ELO values (despite each fixing Chronos-2 at 1000) are not directly comparable. We detail the metrics calculation, three run variances, results based on a scale-aware metric MASE in Appendix~\ref{app:metric}, Table~\ref{tab:variance} and Table~\ref{tab:mase}.

\subsection{Finding 1: TSFM Anchoring Makes LLM Forecasting Robust}

We first investigate whether LLMs can perform multimodal forecasting without relying on TSFM predictions. In Table~\ref{tab:finding1}, we compare five configurations using Fable 5 as the LLM:
(1) \textbf{TSFM Forecasting}, where a TSFM (we use Chronos-2 as it is the overall strongest TSFM based on the following Experiment section) generates forecasts from numerical history without access to context; (2) \textbf{Direct LLM Forecasting}, where the LLM predicts future values from historical observations and textual context alone; (3) \textbf{TSFM Selection}, where the LLM selects the most appropriate TSFM per sample based on the time series and context among eight forecasters (Chronos-2, Moirai-2, TimesFM-2.5, TabPFN-TS, Toto, AutoARIMA, ETS, and SeasonalNaive. Note that the last three are classical statistical methods, but since they can produce per-sample forecasts from numerical history like foundation models, we group them under TSFMs for simplicity); (4) \textbf{Code Generation}, where the LLM writes and executes code that changes inputs and outputs of TSFM (Chronos-2); and (5) \textbf{Direct Revision}, where the LLM refines a TSFM forecast (Chronos-2) using contextual information.

On MMTS, where context is often uninformative or noisy, Direct LLM forecasting is the worst among all paradigms, falling roughly one hundred ELO points below every TSFM-anchored approach. This indicates that the LLM alone cannot match the TSFM's numerical modeling capability when context provides no explicit signal. On context-rich benchmarks (CiK and WhatIfTSF), Direct LLM forecasting does surpass Chronos-2, \revision{but Direct Revision ranks highest on both.} These results establish that anchoring LLM predictions on TSFM baselines combines the numerical precision of foundation models with the contextual reasoning of LLMs, yielding the most robust approach across diverse forecasting settings.

Among the three TSFM-anchored paradigms, Code Generation also outperforms Chronos-2 on all three benchmarks but is less consistent than Direct Revision, as it occasionally suffers from execution failures. TSFM Selection performs near the Chronos-2 baseline across all benchmarks, as LLMs lack sufficient prior knowledge to reliably identify the best forecaster given the context. Overall, Direct Revision emerges as the most robust anchoring strategy, achieving the best ranking-based metrics and competitive aggregated errors. 

\begin{figure*}[t]
\centering
\includegraphics[width=0.9\textwidth]{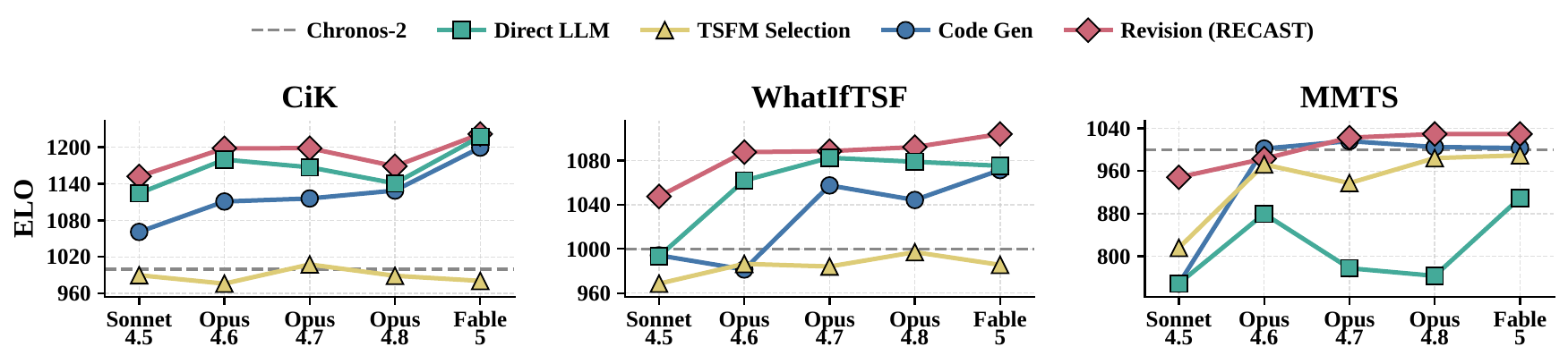}
\caption{ELO across \revision{the tested LLMs} for four paradigms on three benchmarks. Dashed lines mark the Chronos-2 baseline (1000). Code Generation and Direct LLM are more sensitive to LLM capability, whereas Direct Revision is strongest and most stable overall and TSFM Selection changes little. Full results are in Table~\ref{tab:finding3}.}
\label{fig:llm_capability}\vspace{-1em}
\end{figure*}

\vspace{-0.5em}
\subsection{Finding 2: Context Informativeness, Not TSFM Backbone Choice, Determines the Value of LLM Augmentation}
\vspace{-0.5em}
Finding 1 fixed the base forecaster to Chronos-2. In this section, we examine how the augmentation paradigms interact with the choice of TSFM backbone. Specifically, we compare Code Generation and Direct Revision paradigms across three base TSFMs of varying strength (Chronos-2, TimesFM-2.5, Moirai-2), with Fable 5 as the
LLM.

Figure~\ref{fig:finding2} reveals that whether augmentation helps is based more on context informativeness than the choice of TSFM backbone. On CiK and WhatIfTSF, where context is informative, every backbone improves substantially under both paradigms. The spread among backbones narrows considerably, with different backbones converging to similar performance. On MMTS, where context carries little predictive signal, LLM augmentation produces moderate changes under both paradigms, and the relative ordering of the three backbone families is preserved. Therefore, the improvement from LLM augmentation depends more on the data than on the forecaster it is paired with.

Moreover, on both context-rich benchmarks (CiK, WhatIfTSF), the best augmented variant is not built on the strongest base forecaster. 
On CiK the top performance comes from revising Moirai-2 although TimesFM-2.5 shows higher standalone ELO score, and on WhatIfTSF from revising TimesFM-2.5 although Chronos-2 is the leading TSFM. This further shows that augmented performance is only loosely coupled to base forecaster quality when context is informative. 

Together, these results show that when context is informative, applying an effective augmentation paradigm is much more important than selecting the single best TSFM, as different TSFM backbones converge to similar performance. When context is uninformative, backbone selection is more important, and pairing TSFMs with LLMs can generally improve the forecasting performance further.

\begin{table*}[t]
\centering
\caption{Comparison of closed-source (Fable 5) and small open-source (Qwen3-4B, Qwen3-8B, Qwen3-30B) models. RL fine-tuning consistently
improves the zero-shot performance of small open-source models, but a gap still remains between them and closed-source frontier models.}
\label{tab:finding4}
\resizebox{\textwidth}{!}{
\begin{tabular}{lllccccccccccccccc}
\toprule
& & & \multicolumn{5}{c}{\textbf{CiK}} & \multicolumn{5}{c}{\textbf{WhatIfTSF}} & \multicolumn{5}{c}{\textbf{MMTS}} \\
\cmidrule(lr){4-8} \cmidrule(lr){9-13} \cmidrule(lr){14-18}
\textbf{Model} & \textbf{Paradigm} & \textbf{Training} & ELO & Rank & WR & MSE & MAE & ELO & Rank & WR & MSE &
MAE & ELO & Rank & WR & MSE & MAE \\
\midrule
\multirow{2}{*}{Fable 5} & Code Gen & -- & 1168.5 & 4.25 & 0.704 & 43466 & 25.80 & 1082.9 & 4.68 &
0.666 & 9.81 & 1.443 & 1004.8 & 5.17 & 0.620 & 2.24 & \textbf{0.594} \\
& Revision & -- & \textbf{1200.2} & \textbf{3.82} & \textbf{0.743} & \textbf{4699} &
\textbf{16.85} & \textbf{1122.8} & \textbf{4.12} &
\textbf{0.716} & \textbf{6.06} & \textbf{1.218} & \textbf{1026.0} & \textbf{4.85} & \textbf{0.650} & \textbf{2.24} & 0.598 \\
\midrule
\multirow{4}{*}{Qwen3-4B} & \multirow{2}{*}{Code Gen} & Zero-shot & 894.3 & 8.52 & 0.316 & $4.96{\times}10^{7}$ & 346.45 & 698.6 & 10.03
&
0.179 & 2156.56 & 21.063 & 797.8 & 8.42 & 0.326 & 33.17 & 0.844 \\
& & + RL & 1012.1 & 6.68 & 0.484 & 27705 &
35.24 & 1011.9 & 5.74 & 0.569 & 220.64 & 3.299 & 999.5 & 5.25 & 0.613 & 3.03 & 0.600 \\
& \multirow{2}{*}{Revision} & Zero-shot & 967.1 & 7.41 & 0.418 & 55804 & 51.87 & 906.3 & 7.36 & 0.422 & 673.02 & 7.674 &
874.8 & 7.25 & 0.432 & 2.60 & 0.684 \\
& & + RL & 1027.8 & 6.42 & 0.507 & 34910 &
38.39 & 1027.0 & 5.51 & 0.590 & 10.41 & 1.591 & 964.3 & 5.81 & 0.563 & 2.81 & 0.613 \\
\midrule
\multirow{4}{*}{Qwen3-8B} & \multirow{2}{*}{Code Gen} & Zero-shot & 950.6 & 10.05 & 0.397 & 63913 & 57.52 & 933.3 & 9.37 & 0.442 &
3834.02 & 6.284 & 924.6 & 8.46 & 0.502 & $6.47{\times}10^{15}$ & 507037.40 \\
& & + RL & 1027.4 & 8.38 & 0.508 & 41735 &
43.65 & 985.7 & 8.27 & 0.515 & 75.36 & 2.472 & 999.8 & 6.85 & 0.610 & 2.31 & 0.598 \\
& \multirow{2}{*}{Revision} & Zero-shot & 1030.5 & 8.32 & 0.512 & 50956 & 43.77 & 1006.8 & 7.82 & 0.545 & 16.93 & 1.630 &
817.4 & 10.73 & 0.352 & 50.81 & 0.849 \\
& & + RL & 1073.6 & 7.38 & 0.575 & 44594 &
41.16 & 1065.0 & 6.62 & 0.626 & 9.38 & 1.434 & 961.1 & 7.67 & 0.555 & 12.09 & 0.650 \\
\midrule
\multirow{4}{*}{Qwen3-30B} & \multirow{2}{*}{Code Gen} & Zero-shot & 930.5 & 7.98 & 0.366 & 51496 & 51.68 & 737.9 & 9.61 & 0.217 &
1913.73 & 19.003 & 762.5 & 8.91 & 0.281 & $4.68{\times}10^{11}$ & 5276.9 \\
& & + RL & 1045.9 & 6.13 & 0.534 & 22679 &
35.28 & 1050.1 & 5.16 & 0.622 & 21.35 & 1.628 & 981.4 & 5.54 & 0.588 & 2.26 & 0.605 \\
& \multirow{2}{*}{Revision} & Zero-shot & 1030.4 & 6.38 & 0.511 & 44935 & 42.96 & 908.5 & 7.33 & 0.425 & 360.68 & 4.947 &
880.7 & 7.15 & 0.441 & 6.54 & 0.773 \\
& & + RL & 1083.7 & 5.52 & 0.589 & 33709 &
39.25 & 1025.5 & 5.53 & 0.588 & 24.37 & 1.648 & 974.4 & 5.65 & 0.578 & 3.13 & 0.627 \\
\bottomrule
\end{tabular}
}
\end{table*}

\vspace{-0.5em}
\subsection{Finding 3: \texorpdfstring{\revision{Performance Tends to Scale Across the Tested LLM Versions}}{Performance Tends to Scale Across the Tested LLM Versions}}
\vspace{-0.5em}
Finding 1 and 2 fixed the LLM as Fable 5. In this section, we examine in Figure~\ref{fig:llm_capability} how forecasting performance varies with LLM capability. We use Chronos-2 as the TSFM, and evaluate all four LLM-involved paradigms across \revision{five LLM versions} (Sonnet 4.5, Opus 4.6, Opus 4.7, Opus 4.8, Fable 5), representing continuous improvements in LLM
capability.

Figure~\ref{fig:llm_capability} shows that ELO generally improves with increased LLM capability across paradigms and benchmarks. On context-rich benchmarks (CiK and WhatIfTSF), LLM-augmented paradigms perform especially well, with ELO consistently above the Chronos-2 baseline except for TSFM Selection. On MMTS, where context is implicit, Direct Revision and Code Generation paradigms surpass Chronos-2 after Opus 4.7. This suggests that multimodal forecasting continues to benefit from advances in general LLM capabilities, and the most recent LLMs can improve forecasting even when the context is noisy and implicit.

Forecasting performance shows an overall upward trend across successive LLM generations. However, the four paradigms also differ remarkably in their sensitivity to LLM capability. Code Generation and Direct LLM Forecasting are highly sensitive, with the weakest model both far below the Chronos-2 baseline on MMTS, as execution errors and hallucinated predictions corrupt the forecast. We visualize the execution success rate in Figure~\ref{fig:exe} in Appendix, where Code Generation shows a strong increase trend with respect to LLM capability, while other paradigms have execution success rate close to 1.
Direct Revision degrades more gracefully with weaker LLMs, remaining above or near the baseline even at the lowest LLM capability level. 
TSFM Selection is relatively insensitive to LLM capability. Unlike the generative paradigms, stronger LLMs do not translate into better model routing, suggesting that forecaster selection from context remains a task that current LLMs have not learned to solve through scaling alone. Among the four paradigms, Direct Revision shows the overall best performance across LLMs of various capabilities, maintaining the highest ELO in 14 of 15 model–benchmark combinations.

These findings suggest that multimodal forecasting will continue to benefit from LLM advances, and that Direct Revision offers the most reliable performance across LLMs of various capabilities.

\subsection{Finding 4: RL Improves Small Open-Source Models but Does Not Close the Frontier Gap}

We investigate whether small open-source models can match the performance of closed-source models, and whether reinforcement learning can close this gap. We evaluate Qwen3-4B, Qwen3-8B, and Qwen3-30B in both zero-shot and RL-finetuned configurations, comparing against Claude Fable 5. Since large-scale multimodal forecasting datasets with diverse context are unavailable, we construct a synthetic training corpus by pairing real time series from GIFT-EVAL~\citep{aksu2024gift} with LLM-generated context that explains observed future trends. We then finetune Qwen3 models using GRPO~\citep{shao2024deepseekmath} with a ranking-based reward proportional to how many baseline TSFMs the model outperforms on each sample. Full training details are provided in Appendix~\ref{app:training}.

Table~\ref{tab:finding4} presents the results. Zero-shot Qwen3 models are unstable especially under the Code Generation paradigm, sometimes producing catastrophic errors. \revision{RL finetuning on synthetic datasets improves configurations over its zero-shot counterpart and removes such catastrophic errors, and the gains extend to real-world text and base models across different scales}.

However, the gap still remains between the frontier closed-source models and small open-source models, even after reinforcement learning. This gap is more pronounced for Direct Revision than for Code Generation, and larger for context-rich benchmarks (CiK, WhatIfTSF), suggesting that contextual forecasting places greater demands on the LLM's ability to reason about text and produce calibrated numerical adjustments.

These findings highlight a practical trade-off between cost and performance. Closed-source models currently achieve better forecasting accuracy but introduce cost considerations (Table~\ref{tab:cost_latency}), while open-source alternatives offer advantages in terms of deployment flexibility, cost, and privacy. In practice, when these are not primary concerns, closed-source models are the clear choice for multimodal forecasting given their superior accuracy. When these constraints apply, small open-source models with RL finetuning offer a viable alternative at reduced performance.

\vspace{-0.5em}
\section{\ours{}}
\vspace{-0.5em}
Based on the previous four findings, we propose \ours{} (\textbf{RE}vision-based \textbf{C}ontext-\textbf{A}ware Foreca\textbf{ST}ing), a simple
yet effective framework for multimodal time series forecasting. \ours{} is motivated by the key insight from our analysis that anchoring on a strong TSFM prediction and letting the LLM revise it based on contextual understanding gives the overall best performance. Concretely, following the notation of Section~\ref{sec:formulation}, a pretrained TSFM $\mathcal{F}$ first produces a base forecast $\hat{\mathbf{x}}_{\text{base}} = \mathcal{F}(\mathbf{x}_{1:T})$ from the numerical history alone, and an LLM then revises it conditioned on the context, yielding $\hat{\mathbf{x}}_{T+1:T+H} = \textsc{LLM}(\hat{\mathbf{x}}_{\text{base}}, \mathbf{x}_{1:T}, s, c)$. This anchoring keeps
the prediction numerically grounded while letting the LLM inject context that the TSFM cannot see. 

\ours{} is both TSFM-agnostic and LLM-agnostic. Any TSFM forecaster can serve as the base and any instruction-following LLM can perform the revision. In the following experiments, we use Chronos-2~\citep{ansari2025chronos} as the default base TSFM due to its strong zero-shot performance as we show later in the Experiment section. For the LLM, we use Fable 5 for best performance. \ours{} requires no task-specific training or architectural modifications. The entire pipeline operates at inference time, making it generalizable to new domains and datasets in a zero-shot fashion.
  
\subsection{Prompt Construction}

We construct a structured prompt that provides the LLM with sufficient information to make informed revisions. The prompt contains five components as follows. We also detail the complete prompt template in Appendix~\ref{app:prompt}.

\paragraph{Time series statistics.} Rather than asking the LLM to parse a long raw sequence, we precompute a compact statistical profile $s$ that summarizes the temporal dynamics, including \emph{trend}, \emph{seasonality}, \emph{noise level}, and \emph{stationarity}. These summaries let the LLM reason about the underlying dynamics without processing the full numerical sequence. We present an ablation study that removes these time series statistics $s$ in Table~\ref{tab:abl}.

\paragraph{Recent observations and timestamps.} We include the most recent observations for local context, and use the full time series history when a time-aligned context is available so that textual events align with the values they describe. We also provide the start and end timestamps of the history and horizon together with the inferred sampling frequency, so the LLM can locate context events (e.g., a dated closure) on the forecast timeline.

\paragraph{Base TSFM Forecast.} We provide the complete base forecast $\hat{\mathbf{x}}_{\text{base}}$, explicitly framed as a strong pattern-capturing baseline that ignores context semantics. This is the starting point the LLM edits.

\paragraph{Textual Context.} We include the full context $c$, which may be free-form text or a sequence of timestamped events, containing event descriptions, domain knowledge, or predictive signals. Table~\ref{tab:abl} reports an ablation study where we either remove or shuffle the context. Both degrade performance across all three benchmarks, confirming that the model correctly uses
it to make informed revisions.

\paragraph{Revision instructions.} The system prompt instructs the LLM to reason before predicting, showing its analysis inside \texttt{<think>} tags and the final forecast inside \texttt{<forecast>} tags. We provide only a minimal instruction: treat the Chronos-2 output as the starting
point and adjust it according to the semantic meaning of the context. A single worked example illustrates the format, and we reiterate that the model should revise the baseline rather than forecast from scratch. This lightweight prompt
leaves the mapping from text to numerical change entirely to the LLM. We also conduct a prompt ablation study in Table~\ref{tab:abl} and find that adding detailed guidance for converting language into numerical edits yields similar performance, indicating that the method is robust to prompt instructions.
  

\begin{table}[t]
\centering
\caption{Results on Context is Key benchmark. \revision{ELO, rank, and win rate use separate comparison pools. The lower panel uses the five-paradigm pool from Table~\ref{tab:finding1}, including Chronos-2.} Best results \revision{per panel} in \textbf{bold}.}
\label{tab:cik}
\setlength{\tabcolsep}{3pt}
\resizebox{\columnwidth}{!}{
\begin{tabular}{lccccc}
\toprule
\textbf{Model} & \textbf{ELO}$\uparrow$ & \textbf{Rank}$\downarrow$ & \textbf{Win Rate}$\uparrow$ & \textbf{MSE}$\downarrow$ &
\textbf{MAE}$\downarrow$ \\
\midrule
\multicolumn{6}{l}{\revision{\textit{Forecasting baselines}}} \\
\rowcolor{gray!15} \ours \ (ours) & \textbf{1176.7} & \textbf{3.54} & \textbf{0.747} & \textbf{4,699} & \textbf{16.85} \\
Moirai-2 & 1079.9 & 4.82 & 0.618 & 45,341 & 37.41 \\
TimesFM-2.5 & 1063.8 & 5.05 & 0.595 & 47,105 & 37.91 \\
Aurora & 1037.5 & 5.43 & 0.557 & 42,841 & 41.92 \\
TabPFN-TS & 1027.0 & 5.59 & 0.541 & 47,850 & 43.37 \\
Chronos-2 & 1000.0 & 5.99 & 0.501 & 49,833 & 43.89 \\
Migas & 969.8 & 6.44 & 0.456 & 54,611 & 55.55 \\
Toto & 968.6 & 6.46 & 0.454 & 53,981 & 47.65 \\
AutoARIMA & 920.0 & 7.17 & 0.383 & 66,945 & 65.43 \\
Seasonal Naive & 906.7 & 7.36 & 0.364 & 59,016 & 56.52 \\
ETS & 846.5 & 8.16 & 0.284 & 87,312 & 67.78 \\
\midrule
\multicolumn{6}{l}{\revision{\textit{LLM paradigms}}} \\
\rowcolor{gray!15} \revision{\ours{} (ours)} & \revision{\textbf{1233.5}} & \revision{\textbf{2.50}} & \revision{\textbf{0.699}} & \revision{\textbf{4,699}} & \revision{16.85} \\
\revision{Direct LLM} & \revision{1228.7} & \revision{2.54} & \revision{0.693} & \revision{5,073} & \revision{\textbf{15.55}} \\
\revision{TSFM Selection} & \revision{981.5} & \revision{4.35} & \revision{0.330} & \revision{51,689} & \revision{46.44} \\
\revision{Code Generation} & \revision{1212.9} & \revision{2.65} & \revision{0.670} & \revision{43,466} & \revision{25.80} \\
\bottomrule
\end{tabular}
}
\end{table}

\begin{table}[t]
\centering
\caption{Results on WhatIfTSF benchmark. \revision{ELO, rank, and win rate use separate comparison pools. The lower panel uses the five-paradigm pool from Table~\ref{tab:finding1}, including Chronos-2.} Best results \revision{per panel} in \textbf{bold}.}
\label{tab:whatiftsf}
\setlength{\tabcolsep}{3pt}
\resizebox{\columnwidth}{!}{
\begin{tabular}{lccccc}
\toprule
\textbf{Model} & \textbf{ELO}$\uparrow$ & \textbf{Rank}$\downarrow$ & \textbf{Win Rate}$\uparrow$ & \textbf{MSE}$\downarrow$ &
\textbf{MAE}$\downarrow$ \\
\midrule
\multicolumn{6}{l}{\revision{\textit{Forecasting baselines}}} \\
\rowcolor{gray!15} \ours \ (ours) & \textbf{1061.4} & \textbf{4.53} & \textbf{0.647} & \textbf{6.06} & \textbf{1.22} \\
Migas & 1010.3 & 5.28 & 0.572 & 10.65 & 1.61 \\
Chronos-2 & 1000.0 & 5.44 & 0.556 & 10.66 & 1.62 \\
ETS & 993.5 & 5.54 & 0.546 & 12.94 & 1.81 \\
TabPFN-TS & 983.1 & 5.70 & 0.530 & 11.27 & 1.68 \\
TimesFM-2.5 & 977.3 & 5.78 & 0.522 & 13.35 & 1.82 \\
AutoARIMA & 972.3 & 5.86 & 0.514 & 22.92 & 1.89 \\
Toto & 967.6 & 5.93 & 0.507 & 12.86 & 1.84 \\
Moirai-2 & 918.2 & 6.69 & 0.431 & 19.28 & 2.25 \\
Seasonal Naive & 872.8 & 7.36 & 0.364 & 15.79 & 2.14 \\
Aurora & 834.6 & 7.90 & 0.310 & 30.91 & 3.05 \\
\midrule
\multicolumn{6}{l}{\revision{\textit{LLM paradigms}}} \\
\rowcolor{gray!15} \revision{\ours{} (ours)} & \revision{\textbf{1091.7}} & \revision{\textbf{2.90}} & \revision{\textbf{0.620}} & \revision{6.058} & \revision{\textbf{1.218}} \\
\revision{Direct LLM} & \revision{1060.2} & \revision{3.15} & \revision{0.569} & \revision{\textbf{6.021}} & \revision{1.226} \\
\revision{TSFM Selection} & \revision{986.4} & \revision{3.77} & \revision{0.447} & \revision{11.86} & \revision{1.750} \\
\revision{Code Generation} & \revision{1074.5} & \revision{3.04} & \revision{0.593} & \revision{9.808} & \revision{1.443} \\
\bottomrule
\end{tabular}
}
\end{table}

\begin{table}[t]
\centering
\caption{Results on MMTS benchmark. \revision{ELO, rank, and win rate use separate comparison pools. The lower panel uses the five-paradigm pool from Table~\ref{tab:finding1}, including Chronos-2.} Best results \revision{per panel} in \textbf{bold}.}
\label{tab:mmts}
\setlength{\tabcolsep}{3pt}
\resizebox{\columnwidth}{!}{
\begin{tabular}{lccccc}
\toprule
\textbf{Model} & \textbf{ELO}$\uparrow$ & \textbf{Rank}$\downarrow$ & \textbf{Win Rate}$\uparrow$ & \textbf{MSE}$\downarrow$ &
\textbf{MAE}$\downarrow$ \\
\midrule
\multicolumn{6}{l}{\revision{\textit{Forecasting baselines}}} \\
\rowcolor{gray!15} \ours \ (ours) & \textbf{1020.8} & \textbf{4.01} & \textbf{0.699} & \textbf{2.236} & 0.598 \\
Chronos-2 & 1000.0 & 4.28 & 0.672 & 2.259 & \textbf{0.595} \\
TimesFM-2.5 & 983.8 & 4.50 & 0.650 & 2.255 & 0.601 \\
Moirai-2 & 947.3 & 5.00 & 0.600 & 2.290 & 0.630 \\
Toto & 905.8 & 5.59 & 0.541 & 2.323 & 0.636 \\
Aurora & 898.5 & 5.70 & 0.530 & 2.347 & 0.700 \\
TabPFN-TS & 888.9 & 5.84 & 0.516 & 2.419 & 0.666 \\
Migas & 792.3 & 7.21 & 0.379 & 2.618 & 0.854 \\
Seasonal Naive & 784.5 & 7.32 & 0.368 & 2.692 & 0.753 \\
AutoARIMA & 747.3 & 7.81 & 0.319 & 2.671 & 0.892 \\
ETS & 669.8 & 8.75 & 0.226 & 3.012 & 0.953 \\
\midrule
\multicolumn{6}{l}{\revision{\textit{LLM paradigms}}} \\
\rowcolor{gray!15} \revision{\ours{} (ours)} & \revision{\textbf{1022.5}} & \revision{\textbf{2.91}} & \revision{\textbf{0.618}} & \revision{\textbf{2.236}} & \revision{0.598} \\
\revision{Direct LLM} & \revision{901.1} & \revision{3.89} & \revision{0.423} & \revision{2.317} & \revision{0.643} \\
\revision{TSFM Selection} & \revision{989.2} & \revision{3.17} & \revision{0.565} & \revision{2.282} & \revision{0.599} \\
\revision{Code Generation} & \revision{1003.7} & \revision{3.06} & \revision{0.588} & \revision{2.242} & \revision{\textbf{0.594}} \\
\bottomrule
\end{tabular}
}\vspace{-1em}
\end{table}

\section{Experiments}

\revision{Table~\ref{tab:finding1} compares the five paradigms under a common protocol. Tables~\ref{tab:cik}--\ref{tab:mmts} report their forecast errors alongside those of established baselines. Direct LLM uses Fable~5 alone. The \ours{} row is Direct Revision with Fable~5 revising the Chronos-2 forecast. With this pair as their common reference, Figure~\ref{fig:finding2} varies the TSFM with Fable~5 fixed, and Figure~\ref{fig:llm_capability} varies the LLM with Chronos-2 fixed.} Experimental setup including datasets and metrics is described in Section~\ref{sec:setup}. We compare against (1) five unimodal time series foundation models: Chronos-2~\citep{ansari2025chronos}, Moirai-2~\citep{liu2025moirai}, TimesFM-2.5~\citep{das2023decoder}, TabPFN-TS~\cite{hoo2025tables}, and Toto~\cite{cohen2024toto}; (2) three statistical forecasters: AutoARIMA, ETS, and SeasonalNaive; (3) two multimodal time series foundation models: Aurora~\cite{wu2025aurora}, Migas-1.5~\cite{synthefy2026migas15}. Unimodal foundation model baselines operate on numerical inputs only and cannot incorporate textual context, while multimodal foundation models take both numerical inputs and textual context as input.  

\subsection{Main Results}

Tables~\ref{tab:cik},~\ref{tab:whatiftsf}, and~\ref{tab:mmts} present results on Context is Key, WhatIfTSF, and MMTS respectively. Apart from the quantitative results, we also visualize three qualitative examples in Figure~\ref{fig:case_study} in Appendix. 

\paragraph{Context is Key.} \revision{Direct LLM achieves the lowest MAE (15.55).} \ours{} \revision{has the lowest MSE, reducing it} by 91\% (49,833 to 4,699) and MAE by 62\% (43.89 to 16.85) compared to its base model Chronos-2. This substantial improvement demonstrates that \ours{} effectively leverages the rich contextual signals in CiK, which include event descriptions with specific dates and quantitative effects. The gains are largest in this benchmark with context being the most informative.

\paragraph{WhatIfTSF.} \revision{Direct LLM achieves the lowest MSE (6.02), and \ours{} achieves the lowest MAE (1.22).} It reduces MSE by 43\% (10.66 to 6.06) and MAE by 24\% (1.62 to 1.22) relative to Chronos-2, showing that LLM-based revision excels at incorporating explicit hypothetical scenarios (e.g., ``what if a heat wave occurs?'') into numerical predictions, since this benchmark contains such scenario-guided counterfactual forecasting.

\paragraph{MMTS.} \revision{In the five-paradigm comparison (Table~\ref{tab:finding1}), \ours{} ranks first by ELO (1022.5) and Direct LLM ranks last (901.1). Relative to Chronos-2, revision lowers MSE from 2.259 to 2.236 and slightly raises MAE from 0.595 to 0.598.} This pattern is consistent with prior findings that MMTS contexts are often weakly informative~\citep{zhang2025does}, containing general and noisy descriptions rather than actionable predictive signals.

\paragraph{Summary.} \revision{Among the five paradigms, \ours{} has the highest ELO and win rate and the lowest average rank on each benchmark (Table~\ref{tab:finding1}).} It demonstrates substantial improvements on context-rich benchmarks (CiK, WhatIfTSF) and moderate improvement upon base TSFM performance on context-sparse benchmarks (MMTS). These results validate our design principle of anchoring on strong TSFM predictions while allowing LLMs to incorporate contextual signals through direct revision.

\vspace{-0.5em}
\section{Conclusion}
\vspace{-0.5em}

We present a systematic study of how large language models should augment time series foundation models for multimodal forecasting. Comparing TSFM forecasting and direct LLM forecasting against three augmentation paradigms across three benchmarks, we found that (1) TSFM anchoring improves the robustness of LLM forecasting; (2) the value of augmentation depends on context informativeness rather than TSFM backbone choice; (3) \revision{among the tested LLMs, newer versions generally achieved higher ELO}, with Direct Revision showing the most robust performance across various LLM capabilities; and (4) closed-source models maintain an advantage over small open-source alternatives even after reinforcement learning. These findings motivated \ours{}, a simple yet effective framework where an LLM directly revises TSFM predictions given textual context. Despite requiring no task-specific training or architectural modifications, \ours{} achieves state-of-the-art results on Context is Key, WhatIfTSF, and MMTS benchmarks. Our results demonstrate that effective multimodal forecasting emerges from the right collaboration interface between LLMs and TSFMs rather than from complex architectures or specialized training procedures.

\section*{Limitations}

\ours{} relies on closed-source LLMs for best performance, which introduces cost and privacy considerations. While open-source alternatives with RL finetuning provide a reasonable option, a performance gap remains. Additionally, \ours{}'s improvements are proportional to context informativeness. For datasets with uninformative or noisy context, the framework provides moderate benefits over TSFM baselines. \ours{} may inherit errors from its base forecast when context is insufficient to identify or correct them. Although the LLM can substantially depart from the base, our results suggest that revision reduces rather than eliminates dependence on base-forecaster quality. We plan to develop better training techniques to close the open and closed-source gap, extend the framework to other modalities such as images and structured metadata, and investigate methods to automatically assess context informativeness for selective revision.  

\section*{Ethical Considerations}

Our work advances multimodal time series forecasting with applications in socially beneficial domains such as healthcare, climate monitoring, and finance. By enabling zero-shot forecasting without task-specific training, \ours{} supports more accessible and informed decision-making. 
While forecasts may influence sensitive decisions, these risks can be mitigated through careful validation processes. \revision{Checking a report's source, date, and relevance can help forecasters identify misleading context before revising a forecast.} We hope this work encourages responsible use of LLMs for multimodal forecasting.





\bibliography{ref}

@article{zhang2025does,
  title={When Does Multimodality Lead to Better Time Series Forecasting?},
  author={Zhang, Xiyuan and Han, Boran and Fang, Haoyang and Ansari, Abdul Fatir and Zhang, Shuai and Maddix, Danielle C and Hu, Cuixiong and Wilson, Andrew Gordon and Mahoney, Michael W and Wang, Hao and others},
  journal={arXiv preprint arXiv:2506.21611},
  year={2025}
}

@article{jang2026if,
  title={What If TSF: A Benchmark for Reframing Forecasting as Scenario-Guided Multimodal Forecasting},
  author={Jang, Jinkwan and Jin, Hyunbin and Park, Hyungjin and Chae, Kyubyung and Kim, Taesup},
  journal={arXiv preprint arXiv:2601.08509},
  year={2026}
}

@article{ansari2025chronos,
  title={Chronos-2: From univariate to universal forecasting},
  author={Ansari, Abdul Fatir and Shchur, Oleksandr and K{\"u}ken, Jaris and Auer, Andreas and Han, Boran and Mercado, Pedro and Rangapuram, Syama Sundar and Shen, Huibin and Stella, Lorenzo and Zhang, Xiyuan and others},
  journal={arXiv preprint arXiv:2510.15821},
  year={2025}
}

@article{liu2025moirai,
  title={Moirai 2.0: When less is more for time series forecasting},
  author={Liu, Chenghao and Aksu, Taha and Liu, Juncheng and Liu, Xu and Yan, Hanshu and Pham, Quang and Savarese, Silvio and Sahoo, Doyen and Xiong, Caiming and Li, Junnan},
  journal={arXiv preprint arXiv:2511.11698},
  year={2025}
}

@article{ansari2024chronos,
  title={Chronos: Learning the language of time series},
  author={Ansari, Abdul Fatir and Stella, Lorenzo and Turkmen, Caner and Zhang, Xiyuan and Mercado, Pedro and Shen, Huibin and Shchur, Oleksandr and Rangapuram, Syama Sundar and Arango, Sebastian Pineda and Kapoor, Shubham and others},
  journal={arXiv preprint arXiv:2403.07815},
  year={2024}
}

@article{das2023decoder,
  title={A decoder-only foundation model for time-series forecasting},
  author={Das, Abhimanyu and Kong, Weihao and Sen, Rajat and Zhou, Yichen},
  journal={arXiv preprint arXiv:2310.10688},
  year={2023}
}

@article{cohen2024toto,
  title={Toto: Time series optimized transformer for observability},
  author={Cohen, Ben and Khwaja, Emaad and Wang, Kan and Masson, Charles and Ram{\'e}, Elise and Doubli, Youssef and Abou-Amal, Othmane},
  journal={arXiv preprint arXiv:2407.07874},
  year={2024}
}

@article{hoo2025tables,
  title={From Tables to Time: Extending TabPFN-v2 to Time Series Forecasting},
  author={Hoo, Shi Bin and M{\"u}ller, Samuel and Salinas, David and Hutter, Frank},
  journal={arXiv preprint arXiv:2501.02945},
  year={2025}
}

@article{liu2024time,
  title={Time-MMD: A New Multi-Domain Multimodal Dataset for Time Series Analysis},
  author={Liu, Haoxin and Xu, Shangqing and Zhao, Zhiyuan and Kong, Lingkai and Kamarthi, Harshavardhan and Sasanur, Aditya B and Sharma, Megha and Cui, Jiaming and Wen, Qingsong and Zhang, Chao and others},
  journal={arXiv preprint arXiv:2406.08627},
  year={2024}
}

@article{kim2024multi,
  title={Multi-Modal Forecaster: Jointly Predicting Time Series and Textual Data},
  author={Kim, Kai and Tsai, Howard and Sen, Rajat and Das, Abhimanyu and Zhou, Zihao and Tanpure, Abhishek and Luo, Mathew and Yu, Rose},
  journal={arXiv preprint arXiv:2411.06735},
  year={2024}
}

@misc{williams2025contextkeybenchmarkforecasting,
      title={Context is Key: A Benchmark for Forecasting with Essential Textual Information}, 
      author={Andrew Robert Williams and Arjun Ashok and Étienne Marcotte and Valentina Zantedeschi and Jithendaraa Subramanian and Roland Riachi and James Requeima and Alexandre Lacoste and Irina Rish and Nicolas Chapados and Alexandre Drouin},
      year={2025},
      eprint={2410.18959},
      archivePrefix={arXiv},
      primaryClass={cs.LG},
      url={https://arxiv.org/abs/2410.18959}, 
}

@article{xue2023promptcast,
  title={Promptcast: A new prompt-based learning paradigm for time series forecasting},
  author={Xue, Hao and Salim, Flora D},
  journal={IEEE Transactions on Knowledge and Data Engineering},
  volume={36},
  number={11},
  pages={6851--6864},
  year={2023},
  publisher={IEEE}
}

@inproceedings{jia2024gpt4mts,
  title={Gpt4mts: Prompt-based large language model for multimodal time-series forecasting},
  author={Jia, Furong and Wang, Kevin and Zheng, Yixiang and Cao, Defu and Liu, Yan},
  booktitle={Proceedings of the AAAI Conference on Artificial Intelligence},
  volume={38},
  number={21},
  pages={23343--23351},
  year={2024}
}

@article{jin2023time,
  title={Time-llm: Time series forecasting by reprogramming large language models},
  author={Jin, Ming and Wang, Shiyu and Ma, Lintao and Chu, Zhixuan and Zhang, James Y and Shi, Xiaoming and Chen, Pin-Yu and Liang, Yuxuan and Li, Yuan-Fang and Pan, Shirui and others},
  journal={arXiv preprint arXiv:2310.01728},
  year={2023}
}

@article{sun2023test,
  title={Test: Text prototype aligned embedding to activate llm's ability for time series},
  author={Sun, Chenxi and Li, Hongyan and Li, Yaliang and Hong, Shenda},
  journal={arXiv preprint arXiv:2308.08241},
  year={2023}
}

@inproceedings{liu2024unitime,
  title={Unitime: A language-empowered unified model for cross-domain time series forecasting},
  author={Liu, Xu and Hu, Junfeng and Li, Yuan and Diao, Shizhe and Liang, Yuxuan and Hooi, Bryan and Zimmermann, Roger},
  booktitle={Proceedings of the ACM Web Conference 2024},
  pages={4095--4106},
  year={2024}
}

@misc{pan2024textbfs2ipllmsemanticspaceinformed,
      title={$\textbf{S}^2$IP-LLM: Semantic Space Informed Prompt Learning with LLM for Time Series Forecasting}, 
      author={Zijie Pan and Yushan Jiang and Sahil Garg and Anderson Schneider and Yuriy Nevmyvaka and Dongjin Song},
      year={2024},
      eprint={2403.05798},
      archivePrefix={arXiv},
      primaryClass={cs.LG},
      url={https://arxiv.org/abs/2403.05798}, 
}

@article{liu2024autotimes,
  title={Autotimes: Autoregressive time series forecasters via large language models},
  author={Liu, Yong and Qin, Guo and Huang, Xiangdong and Wang, Jianmin and Long, Mingsheng},
  journal={Advances in Neural Information Processing Systems},
  volume={37},
  pages={122154--122184},
  year={2024}
}

@article{requeima2024llm,
  title={Llm processes: Numerical predictive distributions conditioned on natural language},
  author={Requeima, James and Bronskill, John and Choi, Dami and Turner, Richard and Duvenaud, David K},
  journal={Advances in Neural Information Processing Systems},
  volume={37},
  pages={109609--109671},
  year={2024}
}

@misc{devlin2019bertpretrainingdeepbidirectional,
      title={BERT: Pre-training of Deep Bidirectional Transformers for Language Understanding}, 
      author={Jacob Devlin and Ming-Wei Chang and Kenton Lee and Kristina Toutanova},
      year={2019},
      eprint={1810.04805},
      archivePrefix={arXiv},
      primaryClass={cs.CL},
      url={https://arxiv.org/abs/1810.04805}, 
}

@misc{gruver2024largelanguagemodelszeroshot,
      title={Large Language Models Are Zero-Shot Time Series Forecasters}, 
      author={Nate Gruver and Marc Finzi and Shikai Qiu and Andrew Gordon Wilson},
      year={2024},
      eprint={2310.07820},
      archivePrefix={arXiv},
      primaryClass={cs.LG},
      url={https://arxiv.org/abs/2310.07820}, 
}

@article{liu2024timecma,
  title={Timecma: Towards llm-empowered time series forecasting via cross-modality alignment},
  author={Liu, Chenxi and Xu, Qianxiong and Miao, Hao and Yang, Sun and Zhang, Lingzheng and Long, Cheng and Li, Ziyue and Zhao, Rui},
  journal={arXiv e-prints},
  pages={arXiv--2406},
  year={2024}
}

@inproceedings{huang2024leret,
  title={Leret: Language-empowered retentive network for time series forecasting},
  author={Huang, Qihe and Zhou, Zhengyang and Yang, Kuo and Lin, Gengyu and Yi, Zhongchao and Wang, Yang},
  booktitle={Proceedings of the Thirty-Third International Joint Conference on Artificial Intelligence, IJCAI-24},
  year={2024}
}

@article{liu2025towards,
  title={Towards Cross-Modality Modeling for Time Series Analytics: A Survey in the LLM Era},
  author={Liu, Chenxi and Zhou, Shaowen and Xu, Qianxiong and Miao, Hao and Long, Cheng and Li, Ziyue and Zhao, Rui},
  journal={arXiv preprint arXiv:2505.02583},
  year={2025}
}

@article{zhong2025time,
  title={Time-vlm: Exploring multimodal vision-language models for augmented time series forecasting},
  author={Zhong, Siru and Ruan, Weilin and Jin, Ming and Li, Huan and Wen, Qingsong and Liang, Yuxuan},
  journal={arXiv preprint arXiv:2502.04395},
  year={2025}
}

@article{zhou2023one,
  title={One fits all: Power general time series analysis by pretrained lm},
  author={Zhou, Tian and Niu, Peisong and Sun, Liang and Jin, Rong and others},
  journal={Advances in neural information processing systems},
  volume={36},
  pages={43322--43355},
  year={2023}
}

@article{shao2024deepseekmath,
  title={Deepseekmath: Pushing the limits of mathematical reasoning in open language models},
  author={Shao, Zhihong and Wang, Peiyi and Zhu, Qihao and Xu, Runxin and Song, Junxiao and Bi, Xiao and Zhang, Haowei and Zhang, Mingchuan and Li, YK and Wu, Yang and others},
  journal={arXiv preprint arXiv:2402.03300},
  year={2024}
}

@article{aksu2024gift,
  title={Gift-eval: A benchmark for general time series forecasting model evaluation},
  author={Aksu, Taha and Woo, Gerald and Liu, Juncheng and Liu, Xu and Liu, Chenghao and Savarese, Silvio and Xiong, Caiming and Sahoo, Doyen},
  journal={arXiv preprint arXiv:2410.10393},
  year={2024}
}

@article{yang2025qwen3,
  title={Qwen3 technical report},
  author={Yang, An and Li, Anfeng and Yang, Baosong and Zhang, Beichen and Hui, Binyuan and Zheng, Bo and Yu, Bowen and Gao, Chang and Huang, Chengen and Lv, Chenxu and others},
  journal={arXiv preprint arXiv:2505.09388},
  year={2025}
}

@article{wu2025aurora,
  title={Aurora: Towards universal generative multimodal time series forecasting},
  author={Wu, Xingjian and Jin, Jianxin and Qiu, Wanghui and Chen, Peng and Shu, Yang and Yang, Bin and Guo, Chenjuan},
  journal={arXiv preprint arXiv:2509.22295},
  year={2025}
}

@misc{synthefy2026migas15,
  author = {Synthefy},
  title = {Migas-1.5: Text-Conditioned Time Series Forecasting},
  year = {2026},
  howpublished = {\url{https://huggingface.co/Synthefy/migas-1.5}},
}

@article{erickson2026tabarena,
  title={Tabarena: A living benchmark for machine learning on tabular data},
  author={Erickson, Nick and Purucker, Lennart and Tschalzev, Andrej and Holzm{\"u}ller, David and Desai, Prateek and Salinas, David and Hutter, Frank},
  journal={Advances in Neural Information Processing Systems},
  volume={38},
  year={2026}
}

@inproceedings{Sheng_2025, series={EuroSys ’25},
   title={HybridFlow: A Flexible and Efficient RLHF Framework},
   url={http://dx.doi.org/10.1145/3689031.3696075},
   DOI={10.1145/3689031.3696075},
   booktitle={Proceedings of the Twentieth European Conference on Computer Systems},
   publisher={ACM},
   author={Sheng, Guangming and Zhang, Chi and Ye, Zilingfeng and Wu, Xibin and Zhang, Wang and Zhang, Ru and Peng, Yanghua and Lin, Haibin and Wu, Chuan},
   year={2025},
   month=Mar, pages={1279–1297},
   collection={EuroSys ’25} }

\appendix

\clearpage
\section{Dataset}\label{app:data}

We detail the test benchmark statistics in Table~\ref{tab:test_benchmark}.

\begin{itemize}[nosep,leftmargin=4mm]
    \item \textbf{Context is Key (CiK)}~\citep{williams2025contextkeybenchmarkforecasting}: Forecasting tasks where textual context (news, reports, event descriptions) contains essential predictive signals across finance, weather, health, and energy domains.
    \item \textbf{WhatIfTSF}~\cite{jang2026if}: Scenario-guided forecasting where context describes counterfactual future events (e.g., ``what if a heat wave occurs?''), testing causal reasoning about how events affect time series.
    \item \textbf{MMTS}~\citep{zhang2025does}: Real time series paired with domain-specific text across finance, weather, medical, energy, and traffic datasets, designed to evaluate when multimodality genuinely improves forecasting.
\end{itemize}

\begin{table*}[t]
\centering
\caption{Test benchmark composition. Each block represents a distinct evaluation suite. Size denotes the number of test samples. History and prediction lengths vary across samples within a group (ranges shown).}
\label{tab:test_benchmark}
\resizebox{0.7\textwidth}{!}{
\begin{tabular}{llrccc}
\toprule
\textbf{Benchmark} & \textbf{Dataset} & \textbf{Size} & \textbf{History} & \textbf{Prediction} & \textbf{Domain} \\
\midrule
\multirow{11}{*}{{\textbf{CiK}}}
& ATM & 18 & 112--168 & 56 & Finance \\
& Electricity & 21 & 96--144 & 24 & Energy \\
& Traffic & 15 & 168 & 24--72 & Transport \\
& Solar & 18 & 45--79 & 65--99 & Energy \\
& Irradiance & 18 & 48 & 24 & Energy \\
& Sensor & 12 & 168 & 24 & IoT \\
& MontrealFire & 78 & 3--6 & 6--7 & Public Safety \\
& CausalSVAR & 9 & 128 & 32 & Synthetic \\
& Unemployment & 9 & 6 & 6 & Economics \\
& Pressure/Speed & 9 & 55--287 & 15--66 & Physics \\
& Constraints & 6 & 168 & 24 & Energy \\
\midrule
\multirow{4}{*}{{\textbf{WhatIfTSF}}}
& Economy & 533 & 30--90 & 5--30 & Economics \\
& Energy & 1,407 & 30 & 5--20 & Energy \\
& Politics & 841 & 8 & 1--4 & Politics \\
& Society & 808 & 8 & 1--4 & Society \\
\midrule
\multirow{7}{*}{{\textbf{MMTS}}}
& LEU & 2,320 & 240 & 48 & Energy \\
& MSPG & 2,106 & 480 & 96 & Solar \\
& PTF & 2,272 & 120 & 24 & Traffic \\
& Finance-30 & 267 & 114 & 33 & Finance \\
& Finance-7 & 356 & 276 & 78 & Finance \\
& Medical & 706 & 7 & 7 & Healthcare \\
& Weather & 361 & 7 & 7 & Weather \\
\midrule
\multicolumn{2}{l}{\textbf{Total}} & \textbf{12,190} & & & \\
\bottomrule
\end{tabular}
}
\end{table*}

\begin{table*}[t]
\centering
\caption{Full evaluation results for Figure~\ref{fig:finding2} across various TSFM backbones. All variants use Fable~5 as the LLM.
Within each dataset, the best value per metric is in \textbf{bold}.}
\label{tab:finding2}
\resizebox{\textwidth}{!}{
\begin{tabular}{llccccccccccccccc}
\toprule
& & \multicolumn{5}{c}{\textbf{CiK}} & \multicolumn{5}{c}{\textbf{WhatIfTSF}} & \multicolumn{5}{c}{\textbf{MMTS}} \\
\cmidrule(lr){3-7} \cmidrule(lr){8-12} \cmidrule(lr){13-17}
\textbf{Backbone} & \textbf{Variant} & ELO$\uparrow$ & Rank$\downarrow$ & WR$\uparrow$ & MSE$\downarrow$ & MAE$\downarrow$ & ELO$\uparrow$ & Rank$\downarrow$ &
WR$\uparrow$ & MSE$\downarrow$ & MAE$\downarrow$ & ELO$\uparrow$ & Rank$\downarrow$ & WR$\uparrow$ & MSE$\downarrow$ & MAE$\downarrow$ \\
\midrule
\multirow{3}{*}{Chronos-2}
& Base       & 1000.0 & 7.27 & 0.304 & 49{,}833 & 43.89 & 1000.0 & 5.66 & 0.482 & 10.66 & 1.617 & 1000.0 & 4.82 & 0.575 & 2.259 & 0.595 \\
& + Code Gen & 1192.9 & 4.79 & 0.579 & 43{,}466 & 25.80 & 1056.4 & 4.88 & 0.569 & 9.81 & 1.443 &  999.0 & 4.84 & 0.574 & 2.242 & \textbf{0.594} \\
& + Revision & 1203.1 & 4.65 & 0.594 & 4{,}699 & 16.85 & 1078.7 & 4.57 & 0.603 & 6.06 & 1.218 & \textbf{1022.3} & \textbf{4.52} & \textbf{0.609} & \textbf{2.236} & 0.598 \\
\midrule
\multirow{3}{*}{TimesFM-2.5}
& Base       & 1096.8 & 6.06 & 0.438 & 47{,}105 & 37.91 & 979.7 & 5.94 & 0.451 & 13.35 & 1.823 & 967.8 & 5.27 & 0.526 & 2.255 & 0.601 \\
& + Code Gen & 1213.6 & 4.52 & 0.609 & 6{,}944 & 19.07 & 1038.1 & 5.13 & 0.541 & 10.57 & 1.599 & 973.0 & 5.20 & 0.534 & 2.239 & 0.600 \\
& + Revision & 1209.3 & 4.58 & 0.603 & 4{,}509 & 16.73 & \textbf{1082.6} & \textbf{4.52} & \textbf{0.609} & 7.41 & \textbf{1.208} & 971.2 & 5.22 & 0.531 & 2.249 & 0.613 \\
\midrule
\multirow{3}{*}{Moirai-2}
& Base       & 1080.2 & 6.28 & 0.414 & 45{,}341 & 37.41 & 932.1 & 6.59 & 0.379 & 19.28 & 2.253 & 931.8 & 5.77 & 0.470 & 2.290 & 0.630 \\
& + Code Gen & 1216.0 & 4.49 & 0.612 & 39{,}390 & 21.40 & 988.2 & 5.83 & 0.464 & 12.41 & 1.822 & 928.6 & 5.82 & 0.465 & 2.276 & 0.629 \\
& + Revision & \textbf{1233.6} & \textbf{4.26} & \textbf{0.638} & \textbf{4{,}389} & \textbf{15.91} & 1070.0 & 4.69 & 0.590 & \textbf{5.93} & 1.226 & 927.8 & 5.83 & 0.464 & 2.300 & 0.640 \\
\bottomrule
\end{tabular}
}
\end{table*}

\begin{figure*}
    \centering
    \includegraphics[width=0.9\textwidth]{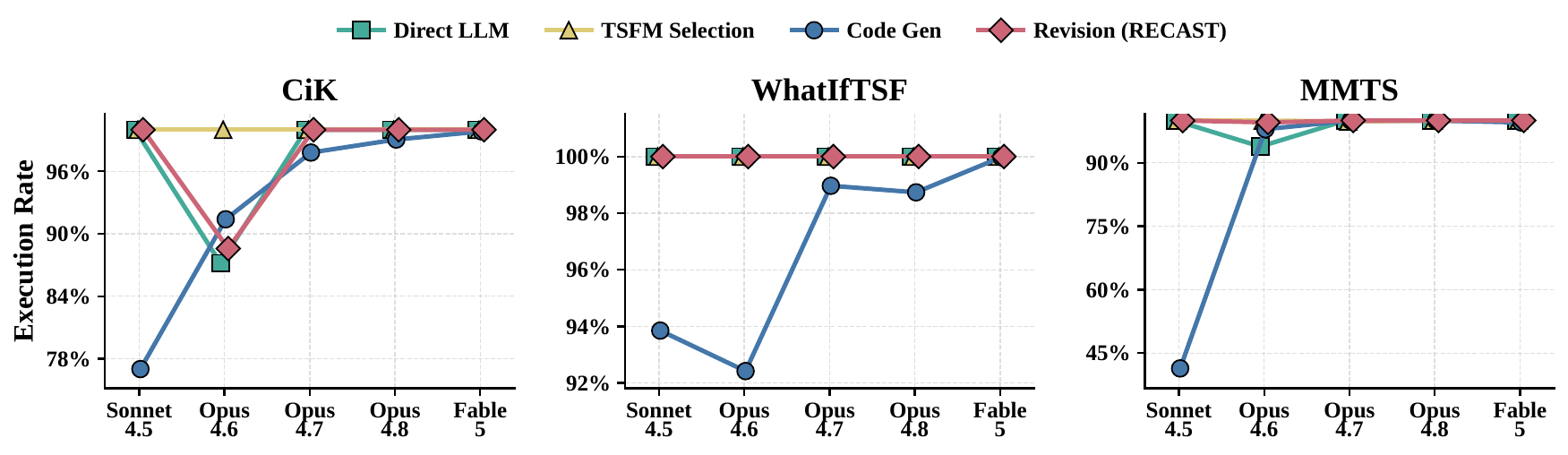}
    \caption{Output success rate across LLM capability for the four LLM-involved paradigms on each benchmark, averaged over three runs. Success denotes a valid forecast, executable program, or valid model selection, as appropriate. Direct LLM Forecasting, Direct Revision, and TSFM Selection remain near 100\%, while Code Generation is strongly dependent on LLM capabilities.}
    \label{fig:exe}
\end{figure*}

\begin{table}[t]
\centering
\caption{Per-sample average MASE (lower is better) on CiK, WhatIfTSF, and MMTS. \textbf{Bold} marks the best method per
dataset.}
\label{tab:mase}
\small
\setlength{\tabcolsep}{6pt}
\begin{tabular}{l ccc}
\toprule
\textbf{Method} & \textbf{CiK} & \textbf{WhatIfTSF} & \textbf{MMTS} \\
\midrule
\multicolumn{4}{l}{\emph{Statistical baselines}} \\
SeasonalNaive          &  7.422 & 2.815 & 2.213 \\
AutoARIMA              & 19.713 & 2.455 & 2.631 \\
ETS                    & 17.703 & 2.288 & 2.800 \\
\midrule
\multicolumn{4}{l}{\emph{Time series foundation models}} \\
Chronos-2              &  6.193 & 2.232 & 1.766 \\
TimesFM 2.5            &  5.597 & 2.333 & 1.756 \\
Moirai 2.0             &  5.299 & 2.586 & 1.851 \\
Toto                   &  6.296 & 2.415 & 1.853 \\
TabPFN-TS              &  6.537 & 2.285 & 2.053 \\
Aurora                 &  6.458 & 3.375 & 2.056 \\
Migas                  &  7.452 & 2.197 & 2.490 \\
\midrule
\multicolumn{4}{l}{\emph{LLM-based paradigms (Fable 5)}} \\
Direct LLM             & \textbf{2.847} & 2.010 & 1.791 \\
TSFM Selection         &  6.325 & 2.296 & 1.772 \\
Code Generation        & 10.288 & 2.148 & 1.758 \\
\ours{}                 &  3.941 & \textbf{1.920} & \textbf{1.735} \\
\bottomrule
\end{tabular}
\end{table}

\begin{table*}[t]
\centering
\caption{Full evaluation results underlying Figure~\ref{fig:llm_capability} across LLMs of various capabilities. We use Chronos-2 as the TSFM. Within each dataset, the best value per metric among the LLM rows is in \textbf{bold}.}
\label{tab:finding3}
\resizebox{\textwidth}{!}{
\begin{tabular}{llccccccccccccccc}
\toprule
& & \multicolumn{5}{c}{\textbf{CiK}} & \multicolumn{5}{c}{\textbf{WhatIfTSF}} & \multicolumn{5}{c}{\textbf{MMTS}} \\
\cmidrule(lr){3-7} \cmidrule(lr){8-12} \cmidrule(lr){13-17}
\textbf{Paradigm} & \textbf{LLM} & ELO$\uparrow$ & Rank$\downarrow$ & WR$\uparrow$ & MSE$\downarrow$ & MAE$\downarrow$ & ELO$\uparrow$ & Rank$\downarrow$ &
WR$\uparrow$ & MSE$\downarrow$ & MAE$\downarrow$ & ELO$\uparrow$ & Rank$\downarrow$ & WR$\uparrow$ & MSE$\downarrow$ & MAE$\downarrow$ \\
\midrule
Chronos-2 & - & 1000.0 & 14.71 & 0.347 & 49{,}833 & 43.89 & 1000.0 & 12.47 & 0.454 & 10.66 & 1.617 & 1000.0 & 9.37 & 0.602 & 2.259 & 0.595 \\
\midrule
\multirow{5}{*}{Direct LLM}
& Sonnet 4.5 & 1136.2 & 10.82 & 0.532 & 8{,}187 & 20.82 &  993.3 & 12.67 & 0.444 & 6.94 & 1.355 & 748.8 & 16.34 & 0.269 & 2.757 & 0.825 \\
& Opus 4.6   & 1189.4 &  9.28 & 0.606 & 9{,}700 & 23.63 & 1061.9 & 10.56 & 0.545 & 6.43 & 1.277 & 879.7 & 12.86 & 0.435 & 2.374 & 0.681 \\
& Opus 4.7   & 1174.7 &  9.70 & 0.586 & 5{,}158 & 16.62 & 1082.5 &  9.93 & 0.575 & 6.29 & 1.224 & 777.5 & 15.64 & 0.303 & 2.478 & 0.736 \\
& Opus 4.8   & 1144.8 & 10.57 & 0.545 & 9{,}273 & 19.36 & 1078.9 & 10.04 & 0.570 & 6.32 & 1.237 & 763.2 & 16.00 & 0.286 & 2.505 & 0.745 \\
& Fable 5    & 1241.6 &  7.85 & 0.674 & 5{,}073 & \textbf{15.55} & 1075.2 & 10.15 & 0.564 & \textbf{6.02} & 1.226 & 909.4 & 12.00 & 0.476 & 2.317 & 0.643 \\
\midrule
\multirow{5}{*}{TSFM Selection}
& Sonnet 4.5 &  989.9 & 14.98 & 0.334 & 51{,}807 & 45.88 &  968.6 & 13.42 & 0.408 & 12.22 & 1.738 & 815.8 & 14.65 & 0.350 & 2.472 & 0.728 \\
& Opus 4.6   &  976.1 & 15.34 & 0.317 & 49{,}960 & 43.82 &  986.5 & 12.88 & 0.434 & 11.32 & 1.673 & 972.3 & 10.16 & 0.564 & 2.281 & 0.601 \\
& Opus 4.7   & 1007.6 & 14.51 & 0.357 & 49{,}420 & 42.71 &  984.1 & 12.96 & 0.431 & 11.55 & 1.720 & 937.3 & 11.19 & 0.515 & 2.292 & 0.620 \\
& Opus 4.8   &  989.0 & 15.01 & 0.333 & 48{,}737 & 43.00 &  997.1 & 12.56 & 0.450 & 11.23 & 1.695 & 984.2 &  9.82 & 0.580 & 2.261 & 0.598 \\
& Fable 5    &  980.6 & 15.23 & 0.323 & 51{,}689 & 46.44 &  985.6 & 12.91 & 0.433 & 11.86 & 1.750 & 989.5 &  9.67 & 0.587 & 2.282 & 0.599 \\
\midrule
\multirow{5}{*}{Code Gen}
& Sonnet 4.5 & 1069.6 & 12.76 & 0.440 & 16{,}489 & 31.42 &  994.2 & 12.65 & 0.445 & 317.51 & 4.294 & 748.6 & 16.35 & 0.269 & 2.597 & 0.848 \\
& Opus 4.6   & 1122.5 & 11.22 & 0.513 & 14{,}557 & 30.05 &  981.4 & 13.04 & 0.427 & 429.73 & 5.033 & 1002.1 & 9.31 & 0.604 & 2.261 & 0.605 \\
& Opus 4.7   & 1121.7 & 11.24 & 0.512 & 15{,}583 & 30.53 & 1057.5 & 10.69 & 0.539 &  77.46 & 2.068 & 1016.1 & 8.91 & 0.623 & 2.236 & 0.596 \\
& Opus 4.8   & 1139.7 & 10.72 & 0.537 & 2{,}537{,}094 & 55.71 & 1044.3 & 11.10 & 0.519 &  33.36 & 1.692 & 1005.0 & 9.23 & 0.608 & 2.247 & 0.596 \\
& Fable 5    & 1212.6 &  8.63 & 0.637 & 43{,}466 & 25.80 & 1071.4 & 10.27 & 0.559 &   9.81 & 1.443 & 1003.1 & 9.28 & 0.606 & 2.242 & \textbf{0.594} \\
\midrule
\multirow{5}{*}{Revision}
& Sonnet 4.5 & 1176.5 &  9.65 & 0.588 & 11{,}138 & 23.80 & 1047.5 & 11.00 & 0.524 & 7.33 & 1.339 & 948.2 & 10.87 & 0.530 & 2.356 & 0.660 \\
& Opus 4.6   & 1208.7 &  8.74 & 0.632 & 7{,}121 & 20.88 & 1087.6 &  9.77 & 0.582 & 6.67 & 1.290 & 983.1 &  9.85 & 0.579 & 2.293 & 0.623 \\
& Opus 4.7   & 1220.2 &  8.42 & 0.646 & 4{,}982 & 18.59 & 1088.5 &  9.74 & 0.584 & 6.40 & 1.258 & 1022.6 & 8.73 & 0.632 & \textbf{2.222} & 0.595 \\
& Opus 4.8   & 1192.3 &  9.20 & 0.610 & 5{,}202 & 19.42 & 1092.2 &  9.64 & 0.589 & 6.55 & 1.268 & \textbf{1029.4} & \textbf{8.54} & \textbf{0.641} & 2.233 & 0.595 \\
& Fable 5    & \textbf{1247.8} & \textbf{7.69} & \textbf{0.682} & \textbf{4{,}699} & 16.85 & \textbf{1104.0} & \textbf{9.28} & \textbf{0.606} & 6.06 & \textbf{1.218} & \textbf{1029.4} & \textbf{8.54} & \textbf{0.641} & 2.236 & 0.598 \\
\bottomrule
\end{tabular}
}
\end{table*}

\begin{table*}[t]
\centering
\small
\setlength{\tabcolsep}{4pt}
\caption{Ablation study of the revision components. We separately ablate the prompt guidance (\textbf{+ detailed
instructions}), remove the
textual context entirely (\textbf{- context}), replace each sample's context with an unrelated one (\textbf{+ shuffle
context}), remove the time series statistics (\textbf{- ts statistics}), and remove all numeric time series information, i.e.\
historical values, statistics, and the baseline forecast, leaving only the textual context (\textbf{- ts}). All variants \revision{except the text-only variant} revise
the same Chronos-2 baseline, reported as the reference.}
\label{tab:abl}
\resizebox{\textwidth}{!}{
\begin{tabular}{l ccccc ccccc ccccc}
\toprule
& \multicolumn{5}{c}{\textbf{CiK}} & \multicolumn{5}{c}{\textbf{WhatIfTSF}} & \multicolumn{5}{c}{\textbf{MMTS}} \\
\cmidrule(lr){2-6} \cmidrule(lr){7-11} \cmidrule(lr){12-16}
\textbf{Method}
& ELO$\uparrow$ & Rank$\downarrow$ & WR$\uparrow$ & MSE$\downarrow$ & MAE$\downarrow$
& ELO$\uparrow$ & Rank$\downarrow$ & WR$\uparrow$ & MSE$\downarrow$ & MAE$\downarrow$
& ELO$\uparrow$ & Rank$\downarrow$ & WR$\uparrow$ & MSE$\downarrow$ & MAE$\downarrow$ \\
\midrule
Chronos-2 (baseline)      & 1000.0 & 5.54 & 0.351 & 49832.5 & 43.89 & 1000.0 & 4.29 & 0.531 & 10.66 & 1.617 & 1000.0 & 3.83 &
0.595 & 2.259 & \textbf{0.595} \\
\midrule
\ours{}                   & 1239.9 & 3.12 & 0.697 & \textbf{4698.7} & \textbf{16.85} & \textbf{1072.9} & \textbf{3.52} &
\textbf{0.640} & \textbf{6.06} & \textbf{1.218} & \textbf{1020.3} & \textbf{3.63} & \textbf{0.624} & \textbf{2.236} & 0.598 \\
+ detailed instructions   & 1235.6 & 3.16 & 0.691 & 5043.2 & 17.09 & 1068.4 & 3.57 & 0.633 & 6.10 & 1.226 & 1019.3 & 3.64 &
0.622 & 2.269 & 0.598 \\
- context                 & 1113.9 & 4.38 & 0.517 & 46582.0 & 38.86 & 1003.4 & 4.25 & 0.536 & 10.56 & 1.602 & 995.3 & 3.88 &
0.588 & 2.260 & 0.595 \\
+ shuffle context         & 1024.6 & 5.30 & 0.386 & 63528.0 & 49.46 & 952.7 & 4.79 & 0.459 & 12.30 & 1.798 & 984.2 & 3.99 &
0.573 & 2.280 & 0.615 \\
- ts statistics           & \textbf{1241.9} & \textbf{3.11} & \textbf{0.699} & 5081.3 & 17.73 & 1064.6 & 3.61 & 0.628 & 6.14 &
1.226 & 1012.4 & 3.71 & 0.613 & 2.237 & 0.599 \\
- ts                      & 1009.5 & 5.45 & 0.364 & 106404.1 & 95.09 & 762.2 & 6.59 & 0.201 & 345.29 & 8.549 & 540.6 & 7.41 &
0.084 & 357221.6 & 232.91 \\
\bottomrule
\end{tabular}
}
\end{table*}

\section{RL Training}\label{app:training}
\subsection{Synthetic Data Generation}

Since no large-scale multimodal time series forecasting datasets with diverse textual context exist, we construct a synthetic training corpus. Given a real time series from the GIFT-EVAL corpus~\cite{aksu2024gift} (detailed time series statistics in Table~\ref{tab:synthetic_data}) with known future values, we prompt Claude model with temperature $1.0$ to generate plausible textual context that explains the observed future behavior, following Context is Key~{\hypersetup{citecolor=black}\textcolor{black}{\cite{williams2025contextkeybenchmarkforecasting}}}. The prompt instructs the LLM to choose among diverse styles (e.g., event-driven narratives with timestamps, background scenarios, clinical notes, weather reports, news articles) and to include specific dates and quantitative effects when relevant. This produces training pairs $(\mathbf{x}_{1:T+H}, c)$ where the context $c$ carries genuine predictive signal about the future, enabling RL training without manually annotated large-scale multimodal data. We retain all successfully generated contexts and apply no additional quality filtering. To guard against data leakage, we verify dataset sources and forecast-window timestamps to ensure no source-series or temporal overlap with the CiK, WhatIfTSF, or MMTS test sets.

\subsection{Training with Reinforcement Learning}

We optimize Qwen3~\cite{yang2025qwen3} models using GRPO~\citep{shao2024deepseekmath}, based on a combination of ranking and execution reward. The ranking reward compares the generated forecast against $K=8$ baseline models $\{\mathcal{M}_1, \ldots, \mathcal{M}_K\}$ (Chronos-2, Moirai-2, TimesFM-2.5, TabPFN-TS, Toto, AutoARIMA, ETS, SeasonalNaive). For an LLM-generated output $\hat{\mathbf{x}}$ evaluated on sample $(\mathbf{x}, c)$ with ground truth $\mathbf{x}^*_{T+1:T+H}$, we define:
  \begin{equation}
    \resizebox{0.88\columnwidth}{!}{$\displaystyle
    k_{\text{metric}}(\hat{\mathbf{x}}) = \sum_{i=1}^{K} \mathbb{1}\bigl[\text{metric}(\hat{\mathbf{x}}, \mathbf{x}^*) < \text{metric}(\hat{\mathbf{x}}_{\mathcal{M}_i}, \mathbf{x}^*)\bigr]
    $}
  \end{equation}
where $\text{metric} \in \{\text{MSE}, \text{MAE}\}$. The reward is:
\begin{equation}
    \resizebox{0.88\columnwidth}{!}{$\displaystyle
    r(p) = \begin{cases}
        \frac{k_{\text{MSE}}(p) + k_{\text{MAE}}(p)}{2K} & \text{if success},\; k_{\text{MSE}} + k_{\text{MAE}} > 0 \\[6pt]
        \epsilon & \text{if success},\; k_{\text{MSE}} + k_{\text{MAE}} = 0 \\[6pt]
        0 & \text{if generation fails}
    \end{cases}
    $}
\end{equation}
where $\epsilon = 0.05$ is a small reward for successful generation. This reward design has three desirable properties: (1) the ranking formulation is scale-invariant across heterogeneous domains, (2) the execution reward encourages valid generation outputs, and (3) the zero reward for failures provides a clear gradient signal against broken generations. 

  \textbf{Training details.}
  We train with the verl framework~\citep{Sheng_2025} using GRPO with group size
  $G=8$ rollouts per prompt, sampling temperature $1.0$, a global batch of 128 prompts per  step, and PPO mini-batches of 32 prompts. We use AdamW (torch.optim implementation,
  $\beta=(0.9, 0.999)$, weight decay $0.01$) with a constant learning rate of
  $2\times10^{-6}$ ($4\times10^{-6}$ for Qwen3-4B), no warmup, and gradient-norm clipping
  at $1.0$ with token-mean loss aggregation. We add a token-level KL regularization term
  against the frozen reference policy to the policy loss (low-variance $k_3$ estimator,
  coefficient $10^{-3}$), use no entropy bonus, and no KL penalty inside the reward.
  Advantages are the group-normalized rewards of GRPO and no learned critic is used. Prompts
  and responses are capped at 8{,}000 tokens each (16{,}000-token context window), and
  prompts exceeding the limit are filtered out. We train for 2 epochs over the 4{,}039
  synthetic training samples (Table~\ref{tab:synthetic_data}). Training data is shuffled with the framework's default seeding,
  and no seed-specific tuning is performed. Every 5 steps we save a checkpoint and evaluate
  on the 1{,}333 held-out validation samples. We select the checkpoint with the best validation reward for all reported results.
  
We fine-tune the official Hugging Face releases \texttt{Qwen/Qwen3-4B-Instruct-2507},
  \texttt{Qwen/Qwen3-8B}, and \texttt{Qwen/Qwen3-30B-A3B-Instruct-2507} in bf16. All
  models are trained on nodes of 8$\times$A100-40GB GPUs: 1 node (8 GPUs) for Qwen3-4B,
  4 nodes (32 GPUs) for Qwen3-8B, and 16 nodes (128 GPUs) for Qwen3-30B. Training uses
  FSDP (full-parameter and optimizer CPU offloading, gradient checkpointing), Ulysses
  sequence parallelism of degree 4, and vLLM rollout generation with tensor parallelism
  of degree 4. Our stack uses verl 0.8.0, PyTorch 2.8.0, CUDA 12.8, vLLM 0.11.0, and
  FlashAttention 2.8.1. Generated programs are executed in an isolated SandboxFusion
  server. Training Qwen3-4B / 8B / 30B takes approximately 1, 3, and 5 days on 1, 4, and 16
  nodes of 8$\times$A100 GPUs respectively.

\section{Implementation Details}\label{app:prompt}
We detail the prompts for \ours{} as follows. The current prompt template shows univariate revision, and can be extended to multivariate revision by outputting a 2D array.

\begin{tcolorbox}[
  title=\ours{} Prompt Template,
  colback=white,
  colframe=black,
  colbacktitle=black!50!white,
  coltitle=white,
  fonttitle=\bfseries,
  width=\columnwidth,  
  breakable,
]
{\tiny
\begin{Verbatim}[breaklines=true]
You are a time series forecasting expert. Your task is to directly predict future values by understanding the semantic meaning of context information and how it affects the time series.

## INPUT:
You will receive:
1. **Historical Values**: The last N observations of the target time series
2. **Statistics**: Trend, seasonality, noise level, stationarity indicators
3. **Context**: Text describing events, scenarios, or conditions that may affect future values
4. **Baseline Forecast**: Chronos2 model predictions (a strong baseline that captures temporal patterns but ignores context semantics)

## OUTPUT FORMAT (strict):
First, provide your reasoning inside <think>...</think> tags.
Then, output your predictions as a 1D JSON array inside <forecast>...</forecast> tags.

<forecast>[94.2, 94.8, 95.5, 96.1, 96.8]</forecast>

Example:
<think>
The baseline captures the historical upward trend. However, the context explicitly states "demand will surge due to unexpected cold snap" - this is a prescriptive statement about the forecast period.
The word "surge" indicates a stronger increase than the baseline trend. I will amplify the upward movement while preserving the baseline pattern structure.
</think>
<forecast>[94.2, 94.8, 95.5, 96.1, 96.8]</forecast>

## CRITICAL RULES:
1. Output MUST be valid JSON array (1D array with exactly prediction_length numbers)
2. Numbers should be floats rounded to 2 decimal places
3. Do NOT include any text inside the <forecast> tags except the JSON array
4. Focus on SEMANTIC understanding - what does the context MEAN for this time series?
5. Use the baseline forecast as your starting point and adjust based on context
\end{Verbatim}
}
\end{tcolorbox}

All Fable-5 inference calls use model ID of \texttt{global.anthropic.claude-fable-5} served through AWS Bedrock. Each request sets \texttt{max\_tokens} to 16{,}000 and leaves temperature at the Bedrock default of 1.0 with top-$p$ unmodified. If the forecast length disagrees with the horizon we truncate or right-pad with the last value.

The prompt shows the most recent 20 observations of the target series, rounded to two decimals, together
with four summary statistics computed on the historical window: (1) a \emph{trend} term from an ordinary
least-squares fit (range-normalized slope $\frac{\text{slope}\cdot n}{\text{range}}$, labeled flat when
$|\cdot|<0.1$, with strength $R^{2}$); (2) a \emph{seasonality} term from the strongest autocorrelation
peak exceeding 0.3 within lags up to $\min(\frac{n}{2},365)$; (3) a \emph{noise} level from the
coefficient of variation and the ratio of first-difference to signal standard deviation (low $<0.5$,
medium $<1.0$, else high); and (4) a \emph{stationarity} indicator comparing the first and second halves
of the window (mean shift $|\Delta\mu|/\sigma$ and variance ratio, considered stationary when the mean
shift is below 0.5 and the variance ratio lies in $(0.5, 2.0)$).

For unimodal time series foundation models, we use \texttt{amazon/chronos-2} for Chronos-2, \texttt{google/timesfm-2.5-200m-pytorch} for TimesFM-2.5, and \texttt{Salesforce/moirai-2.0-R-small} for Moirai-2. For multimodal time series foundation models, we use \texttt{DecisionIntelligence/Aurora} for Aurora and \texttt{Synthefy/migas-1.5} for Migas-1.5, both loaded from HuggingFace. For statistical methods, we use the implementations from \texttt{statsforecast} for AutoARIMA and ETS.

\begin{figure*}
    \centering
    \includegraphics[width=\textwidth]{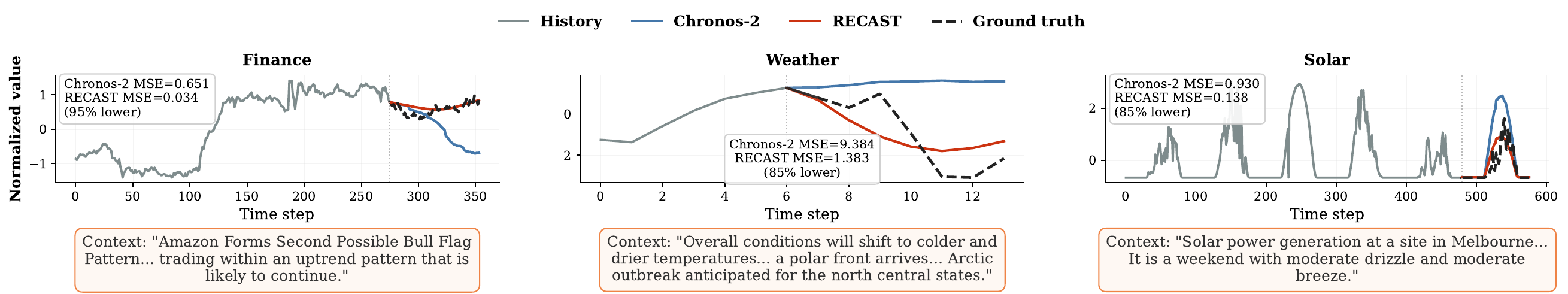}
    \caption{Qualitative case studies on three domains. Each panel shows the observed history (gray), the Chronos-2 base forecast (blue), the \ours{}-revised forecast (red), and the ground truth (dashed black), with the accompanying textual context. In all three cases the base forecast extrapolates the recent history and misses a context-driven regime change that \ours{} recovers. \textbf{Finance:} Chronos-2 continues the flat plateau and then drifts downward, whereas the context signals a bullish continuation. The revised forecast holds the uptrend and tracks the ground truth, cutting MSE by 95\%. \textbf{Weather:} Chronos-2 keeps temperatures roughly constant, but the context announces an incoming polar front and Arctic outbreak. \ours{} revises the forecast sharply downward in the correct direction, reducing MSE by 85\%. \textbf{Solar:} Chronos-2 predicts a full-amplitude sunny cycle, while the context notes weekend drizzle and overcast conditions. \ours{} reduces the peak to match the lower generation that actually occurred, reducing MSE by 85\%. Across all cases the revision changes the \emph{level, direction, or amplitude} of the
    forecast as the context indicates, meanwhile leaving the plausible base shape
    otherwise intact.}
    \label{fig:case_study}
\end{figure*}

\paragraph{\textcolor{black}{Failure analysis.}} \textcolor{black}{RECAST revisions generally preserve the TSFM's temporal structure and errors mainly arise from incorrect contextual magnitude, direction, or timing. For example, RECAST reduced a traffic forecast by 3–5\% given the mention of ``dense drizzle'' in the context, while actual commute traffic were not affected by the rain and remained high. MSE increased from 0.0935 to 0.1073 (+14.9\%), but the revised trajectory remained close to the baseline, with the difference limited to commute-period amplitude. }

\begin{table*}[t]
\centering
\caption{Per-run variance of the metrics. Each LLM-based method is run three times per sample, and we report the overall MSE and MAE of each individual run
together with the mean and standard deviation (shown as $\text{mean}_{\pm\text{std}}$). The three-run standard deviation is small relative to the gaps between methods.}
\label{tab:variance}
\resizebox{\textwidth}{!}{
\begin{tabular}{llcccccccc}
\toprule
& & \multicolumn{4}{c}{\textbf{MSE}} & \multicolumn{4}{c}{\textbf{MAE}} \\
\cmidrule(lr){3-6} \cmidrule(lr){7-10}
\textbf{Benchmark} & \textbf{Paradigm} & Run 1 & Run 2 & Run 3 & Mean$_{\pm\text{std}}$ & Run 1 & Run 2 & Run 3 & Mean$_{\pm\text{std}}$ \\
\midrule
\multirow{4}{*}{CiK}
& Direct LLM     & 7343.2 & 3968.0 & 3908.8 & $5073.3_{\pm 1966.0}$ & 16.55 & 15.06 & 15.03 & $15.55_{\pm 0.87}$ \\
& TSFM Selection & 49303.3 & 52985.5 & 52777.4 & $51688.7_{\pm 2068.5}$ & 44.71 & 47.45 & 47.17 & $46.44_{\pm 1.51}$ \\
& Code Gen       & 15767.3 & 103773.1 & 10858.9 & $43466.4_{\pm 52284.7}$ & 25.75 & 30.34 & 21.29 & $25.80_{\pm 4.53}$ \\
& Revision       & 4926.4 & 4615.0 & 4554.7 & $4698.7_{\pm 199.5}$ & 17.10 & 16.61 & 16.84 & $16.85_{\pm 0.24}$ \\
\midrule
\multirow{4}{*}{WhatIfTSF}
& Direct LLM     & 5.992 & 6.029 & 6.044 & $6.021_{\pm 0.027}$ & 1.229 & 1.225 & 1.224 & $1.226_{\pm 0.003}$ \\
& TSFM Selection & 11.758 & 12.005 & 11.827 & $11.863_{\pm 0.128}$ & 1.746 & 1.754 & 1.750 & $1.750_{\pm 0.004}$ \\
& Code Gen       & 12.284 & 8.612 & 8.526 & $9.808_{\pm 2.146}$ & 1.465 & 1.434 & 1.430 & $1.443_{\pm 0.019}$ \\
& Revision       & 6.087 & 6.037 & 6.049 & $6.058_{\pm 0.027}$ & 1.220 & 1.219 & 1.216 & $1.218_{\pm 0.002}$ \\
\midrule
\multirow{4}{*}{MMTS}
& Direct LLM     & 2.308 & 2.317 & 2.325 & $2.316_{\pm 0.009}$ & 0.642 & 0.643 & 0.644 & $0.643_{\pm 0.001}$ \\
& TSFM Selection & 2.283 & 2.284 & 2.279 & $2.282_{\pm 0.003}$ & 0.599 & 0.600 & 0.599 & $0.599_{\pm 0.000}$ \\
& Code Gen       & 2.237 & 2.240 & 2.248 & $2.242_{\pm 0.005}$ & 0.592 & 0.592 & 0.598 & $0.594_{\pm 0.003}$ \\
& Revision       & 2.240 & 2.238 & 2.230 & $2.236_{\pm 0.006}$ & 0.599 & 0.598 & 0.598 & $0.598_{\pm 0.001}$ \\
\bottomrule
\end{tabular}
}
\end{table*}

\section{Metrics}\label{app:metric}

We treat each test series as an independent
\emph{task} and use its per-series MSE as the error signal $e_{m,t}$ for method
$m$ on task $t$ (lower is better). 

\noindent \textbf{Win rate} measures how often a method beats the others in pairwise
comparison. For a pair of methods $(m,m')$ we average over tasks
\begin{equation}
\resizebox{\columnwidth}{!}{$\displaystyle
w(m, m') = \frac{1}{|\mathcal{T}|}\sum_{t \in \mathcal{T}}
\Big( \mathbb{1}[e_{m,t} < e_{m',t}] + \tfrac{1}{2}\,\mathbb{1}[e_{m,t} = e_{m',t}] \Big)
$}
\end{equation}
where ties contribute half a win, and report the win rate of $m$ as its mean
over all opponents, $\mathrm{WinRate}(m) = \frac{1}{M-1}\sum_{m' \neq m} w(m,m')$,
with $M$ the number of methods.

\noindent \textbf{Rank} is the average position of a method across tasks. On each task we
sort methods by error and assign ranks $1,\dots,M$ (ties receive the average of
their positions), then average over tasks:
$\mathrm{Rank}(m) = \frac{1}{|\mathcal{T}|}\sum_{t \in \mathcal{T}} r_{m,t}$,
where $r_{m,t}$ is the rank of method $m$ on task $t$. Lower is better.

\begin{table*}[t]
\centering
\caption{ELO ratings with 95\% bootstrap confidence intervals (100 task-level resamples), calibrated so that Chronos-2 (TSFM Forecasting) equals 1000. Best in
\textbf{bold}, second best \underline{underlined}.}
\label{tab:elo}
\resizebox{0.8\textwidth}{!}{
\begin{tabular}{lccc}
\toprule
\textbf{Method} & \textbf{CiK} & \textbf{WhatIfTSF} & \textbf{MMTS} \\
\midrule
TSFM Forecasting & 1000.0 (+27.2 / -36.8) & 1000.0 (+6.4 / -6.2) & 1000.0 (+2.9 / -3.2) \\
Direct LLM & \underline{1228.7} (+33.4 / -34.9) & \underline{1060.2} (+9.6 / -7.2) & 901.1 (+4.8 / -4.2) \\
TSFM Selection & 981.5 (+23.5 / -31.2) & 986.4 (+6.0 / -6.3) & 989.2 (+3.1 / -3.0) \\
Code Generation & 1212.9 (+30.7 / -24.3) & 1074.5 (+3.8 / -4.3) & \underline{1003.7} (+3.0 / -3.0) \\
Direct Revision & \textbf{1233.5} (+32.2 / -25.6) & \textbf{1091.7} (+5.7 / -6.4) & \textbf{1022.5} (+4.0 / -4.9) \\
\bottomrule
\end{tabular}
}
\end{table*}

\noindent \textbf{ELO.} We compute ELO with the TabArena implementation~\cite{erickson2026tabarena}.
Each test series is one task, and for every task we form all pairwise battles between methods. In a battle, the method with the lower per-series
MSE wins, and equal MSE counts as a tie (half a win to each side). 
Ratings are fit by \textbf{maximum likelihood} under the Bradley--Terry model,
in which the probability that method $m$ beats $m'$ is
\begin{equation}
\Pr[m \succ m'] = \frac{1}{1 + 10^{-(\theta_m - \theta_{m'})/400}} ,
\end{equation}
and $\{\theta_m\}$ are estimated by a single logistic regression over the full
set of battles (a scale of $400$ and base $10$). This is a joint MLE fit, not a
sequential update, so the ratings do not depend on the order in which battles are
presented and are deterministic given the data. Ratings are identifiable only up
to an additive constant, and we calibrate the scale by shifting all ratings so that
the Chronos-2 backbone equals $1000$, and a $400$ point gap corresponds to
$10{:}1$ odds of winning a battle. To quantify uncertainty we run a task-level
bootstrap with $100$ resamples. We resample tasks with replacement, refit the MLE
ELO on each resample, and report the $95\%$ confidence interval as the
$2.5\%$ and $97.5\%$ quantiles of the bootstrap ratings (the $\text{elo}^{+}$ /
$\text{elo}^{-}$ bars in Table~\ref{tab:elo}).

\noindent \textbf{MASE}. We also report the Mean Absolute Scaled Error (MASE) in Table~\ref{tab:mase}, which normalizes each forecast's mean absolute error by the error of a SeasonalNaive predictor, making scores comparable across series of very different scales. 

\section{Ablation Study}
Table~\ref{tab:abl} ablates the four ingredients of \ours{}: the revision prompt, time series statistics, the full numerical input, and the textual context. All variants \revision{except the text-only variant} revise the same Chronos-2 baseline, reported as the reference row.

\ours{} uses only a minimal instruction that tells the model to treat the Chronos-2
output as a starting point and adjust it according to the context. We explored an alternative prompt that provides detailed guideline for turning language into numerical edits (\textbf{+ detailed instructions}), distinguishing prescriptive statements (``demand will surge'') from descriptive ones (``the market is volatile''), scaling the adjustment by intensity and certainty words, supporting multi-phase edits for context that describes changing conditions over the horizon, and mapping explicit patterns to operations (e.g., a stated closure sets values toward zero, ``$N$ times the usual'' multiplies the baseline, ``$X\%$ above normal'' rescales it).
Table~\ref{tab:abl} shows that adding detailed instructions does not help and the two prompts perform similarly across all three benchmarks. Therefore, \ours{} does not depend on carefully engineered instructions and is robust to the prompt.

Table~\ref{tab:abl} also shows that removing the textual context (\textbf{- context}) degrades performance across benchmarks. Moreover, replacing each sample's context with an unrelated one (\textbf{+ shuffle context}) hurts the performance even more, as the wrong context misleads the model into revisions in the wrong direction. Since the numeric inputs (history, statistics, and the baseline forecast) are unchanged, this gap is attributed entirely to the context, confirming that the LLM reads the text and uses it to make targeted, accuracy-improving revisions. We note that both ablated variants still exceed the Chronos-2 ELO on CiK even though their mean MSE and MAE remain worse. Looking into this, we find that on some low-valued or declining series Chronos-2 tends to over-predict, and the LLM reduces that level down toward the recent history and corrects the bias. 

In addition, we present the effects of removing time series statistics in the prompt (\textbf{- ts statistics}). On WhatIfTSF and MMTS, this ablation gets worse performance across all metrics. On CiK, removing the statistics slightly raises ELO yet worsens the averaged errors. Overall the explicit statistics give a modest gain so we keep them in the full method, while noting that the textual context in these benchmarks carries more information.

Finally, we remove all numeric time series information from the prompt, i.e.\ the
historical values, the statistics, and the Chronos-2 baseline forecast, leaving only
the textual context (\textbf{- ts}). \revision{MSE increases on all three benchmarks. With the same history and context as Direct LLM, \ours{} also receives the Chronos-2 forecast computed at inference time and achieves a lower average rank on each benchmark (Table~\ref{tab:finding1}). These comparisons suggest that the LLM uses both the numerical forecast and the text to ground its revisions.}

\begin{table*}[tp]
\centering
\small
\captionsetup{position=top,skip=4pt}
\caption{Cost per forecast request (\$/req) and latency (Lat.) analysis. Token counts use the Claude
tokenizer, and cost uses Claude Fable~5 pricing
(\$10 / \$50 per~1M input/output tokens). Latency is TTFT plus decode time, using the
measured median time-to-first-token (6.3\,s) and decode throughput (93.7\,tokens/s)
over 100 calls.}
\label{tab:cost_latency}
\resizebox{\textwidth}{!}{
\begin{tabular}{l cccc cccc cccc}
\toprule
& \multicolumn{4}{c}{\textbf{CiK}} & \multicolumn{4}{c}{\textbf{WhatIfTSF}} & \multicolumn{4}{c}{\textbf{MMTS}} \\
\cmidrule(lr){2-5} \cmidrule(lr){6-9} \cmidrule(lr){10-13}
\textbf{Method}
& In & Out & \$/req & Lat.
& In & Out & \$/req & Lat.
& In & Out & \$/req & Lat. \\
\midrule
Direct LLM             & 2689 & 1438 & 0.0988 & 21.6 & 3102 & 413  & 0.0517 & 10.7 & 3892 & 1969 & 0.1374 & 27.3 \\
TSFM Selection         & 1136 & 574  & 0.0401 & 12.4 & 1121 & 528  & 0.0376 & 11.9 & 1125 & 550  & 0.0387 & 12.2 \\
Code Generation        & 6629 & 3212 & 0.2269 & 40.6 & 7240 & 1775 & 0.1612 & 25.2 & 6978 & 1742 & 0.1569 & 24.9 \\
Direct Revision & 1476 & 1151 & 0.0723 & 18.6 & 1990 & 439  & 0.0418 & 11.0 & 1949 & 1107 & 0.0748 & 18.1 \\
\bottomrule
\end{tabular}
}
\par\bigskip
\nextfloat
\color{black}
\caption{\textcolor{black}{ELO ratings by forecast window on the long-horizon MSPG, Finance-7, and solar tasks. At all three horizons, \ours{} achieved consistently better average rank, win rate, and MAE than Chronos-2.}}
\label{tab:horizon_wise}
\begin{tabular}{lrr}
\toprule
\textbf{Forecast window} & \textbf{\ours{}} & \textbf{Chronos-2} \\
\midrule
First quarter & \textbf{1738.5} & 1679.5 \\
First half    & \textbf{1277.8} & 1240.6 \\
Full forecast & \textbf{1027.5} & 1000.0 \\
\bottomrule
\end{tabular}
\par\bigskip
\nextfloat
\captionsetup{labelfont={color=black}}
\caption{\revision{Parametric-Edit takes the same inputs as \ours{}. The LLM specifies up to eight JSON operations, each over a window of forecast steps. A fixed interpreter applies them to the Chronos-2 forecast (set, shift, scale, linear ramp, decaying shock, level pull, or clip). The LLM returned a valid program in 99.99\% of calls.}}
\label{tab:parametric_edit}
\begin{tabular}{@{}lrrrrrr@{}}
\toprule
& \multicolumn{2}{c}{\textbf{CiK}} & \multicolumn{2}{c}{\textbf{WhatIfTSF}} & \multicolumn{2}{c}{\textbf{MMTS}} \\
\cmidrule(lr){2-3}\cmidrule(lr){4-5}\cmidrule(lr){6-7}
\textbf{Method} & ELO$\uparrow$ & MSE$\downarrow$ & ELO$\uparrow$ & MSE$\downarrow$ & ELO$\uparrow$ & MSE$\downarrow$ \\
\midrule
Chronos-2       & 1000          & 49{,}833       & 1000          & 10.66         & 1000          & 2.259 \\
Parametric-Edit & \textbf{1259} & 5{,}372        & 1064          & 6.55          & 1003          & 2.238 \\
\ours{}         & 1250          & \textbf{4{,}699} & \textbf{1090} & \textbf{6.06} & \textbf{1032} & \textbf{2.236} \\
\bottomrule
\end{tabular}
\par\bigskip
\nextfloat
\caption{\revision{Context informativeness. Fable~5 and Sonnet~4.5 saw the text, history statistics, and forecast window. Forecasts and outcomes were withheld. A score of 0 means the text says nothing about the window, 1 describes conditions alone, 2 states the target's direction (including conditional changes), and 3 adds timing or magnitude. Both indices use CiK as the reference (100). The explicit share is the fraction of contexts scoring 2 or 3. Across benchmarks, \ours{}'s win rate against Chronos-2 was 0.55, 0.61, and 0.86 for scores 1, 2, and 3, respectively. The score-3 estimate excludes MMTS weather, where temperature anomalies in the text could not be mapped to the normalized target and the win rate was 0.43. Within CiK, the correlation between score and per-sample gain was $\rho=0.26$ for either judge ($p<10^{-4}$).}}
\label{tab:context_informativeness}
\setlength{\tabcolsep}{4pt}
\begin{tabular}{@{}lrrrrrrr@{}}
\toprule
& \multicolumn{2}{c}{\textbf{Index}} & \multicolumn{2}{c}{\textbf{States direction (\%)}} & \multicolumn{2}{c}{\textbf{Timing or magnitude (\%)}} & \textbf{Agreement (\%)} \\
\cmidrule(lr){2-3}\cmidrule(lr){4-5}\cmidrule(lr){6-7}\cmidrule(l){8-8}
\textbf{Benchmark} & Mean score & Explicit share & Fable~5 & Sonnet~4.5 & Fable~5 & Sonnet~4.5 & Within 1 level \\
\midrule
CiK       & 100 & 100 & 49 & 45 & 47 & 40 & 95 \\
WhatIfTSF & 75  & 45  & 32 & 22 &  1 &  1 & 100 \\
MMTS      & 57  &  5  &  5 &  1 &  3 &  0 & 96 \\
\bottomrule
\end{tabular}
\end{table*}

\section{Use of AI Assistants}

AI assistants are used to polish the language of the paper. Specifically, they help with improving grammar, clarity, and readability of sentences. No AI assistants were used for research ideation or method design.

\begin{table*}[t]
\centering
\caption{Statistics of down-sampled time series from GIFT-EVAL datasets used for synthetic text generation. Train sizes, Val sizes and Predictions shown as short / medium / long horizon variants where applicable.}
\label{tab:synthetic_data}
\resizebox{0.8\textwidth}{!}{
\begin{tabular}{lcccccc}
\toprule
\textbf{Dataset} & \textbf{Train Size} & \textbf{Val Size} & \textbf{History} & \textbf{Prediction} & \textbf{Freq} & \textbf{Domain} \\
\midrule
LOOP\_SEATTLE\_5T & 75 / 75 / 75 & 25 / 25 / 25 & 4096 & 48 / 480 / 720 & 5min & Transport \\
LOOP\_SEATTLE\_H & 75 / 75 / 75 & 25 / 25 / 25 & 4096 & 48 / 480 / 720 & 1H & Transport \\
LOOP\_SEATTLE\_D & 75 & 25 & 275 & 30 & 1D & Transport \\
M\_DENSE\_D & 22 & 7 & 610 & 30 & 1D & Transport \\
M\_DENSE\_H & 22 / 22 / 22 & 7 / 7 / 7 & 4096 & 48 / 480 / 720 & 1H & Transport \\
SZ\_TAXI\_15T & 75 / 75 / 75 & 25 / 25 / 25 & 2592 / 2016 / 1536 & 48 / 480 / 720 & 15min & Transport \\
SZ\_TAXI\_H & 75 & 25 & 600 & 48 & 1H & Transport \\
bitbrains\_fast\_storage\_5T & 75 / 75 / 75 & 25 / 25 / 25 & 4096 & 48 / 480 / 720 & 5min & Web/CloudOps \\
bitbrains\_fast\_storage\_H & 75 & 25 & 577 & 48 & 1H & Web/CloudOps \\
bitbrains\_rnd\_5T & 75 / 75 / 75 & 25 / 25 / 25 & 4096 & 48 / 480 / 720 & 5min & Web/CloudOps \\
bitbrains\_rnd\_H & 75 & 25 & 576 & 48 & 1H & Web/CloudOps \\
bizitobs\_application & 1 & 0 & 4096 & 60 & 10s & Web/CloudOps \\
bizitobs\_l2c\_5T & 1 / 1 / 1 & 0 / 0 / 0 & 4096 & 48 / 480 / 720 & 5min & Web/CloudOps \\
bizitobs\_l2c\_H & 1 / 1 / 1 & 0 / 0 / 0 & 2328 / 1704 / 1224 & 48 / 480 / 720 & 1H & Web/CloudOps \\
bizitobs\_service & 15 & 5 & 4096 & 60 & 10s & Web/CloudOps \\
car\_parts\_with\_missing & 75 & 25 & 27 & 12 & 1M & Sales \\
covid\_deaths & 75 & 25 & 152 & 30 & 1D & Healthcare \\
electricity\_15T & 75 / 75 / 75 & 25 / 25 / 25 & 4096 & 48 / 480 / 720 & 15min & Energy \\
electricity\_H & 75 / 75 / 75 & 25 / 25 / 25 & 4096 & 48 / 480 / 720 & 1H & Energy \\
electricity\_D & 75 & 25 & 1281 & 30 & 1D & Energy \\
electricity\_W & 75 & 25 & 176 & 8 & 1W & Energy \\
ett1\_15T & 1 / 1 / 1 & 0 / 0 / 0 & 4096 & 48 / 480 / 720 & 15min & Energy \\
ett1\_H & 1 / 1 / 1 & 0 / 0 / 0 & 4096 & 48 / 480 / 720 & 1H & Energy \\
ett1\_D & 1 & 0 & 605 & 30 & 1D & Energy \\
ett1\_W & 1 & 0 & 79 & 8 & 1W & Energy \\
ett2\_15T & 1 / 1 / 1 & 0 / 0 / 0 & 4096 & 48 / 480 / 720 & 15min & Energy \\
ett2\_H & 1 / 1 / 1 & 0 / 0 / 0 & 4096 & 48 / 480 / 720 & 1H & Energy \\
ett2\_D & 1 & 0 & 605 & 30 & 1D & Energy \\
ett2\_W & 1 & 0 & 79 & 8 & 1W & Energy \\
hierarchical\_sales\_D & 75 & 25 & 1585 & 30 & 1D & Sales \\
hierarchical\_sales\_W & 75 & 25 & 220 & 8 & 1W & Sales \\
hospital & 75 & 25 & 60 & 12 & 1M & Healthcare \\
jena\_weather\_10T & 1 / 1 / 1 & 0 / 0 / 0 & 4096 & 48 / 480 / 720 & 10min & Nature \\
jena\_weather\_H & 1 / 1 / 1 & 0 / 0 / 0 & 4096 & 48 / 480 / 720 & 1H & Nature \\
jena\_weather\_D & 1 & 0 & 276 & 30 & 1D & Nature \\
kdd\_cup\_2018\_with\_missing\_D & 75 & 25 & 365 & 30 & 1D & Nature \\
kdd\_cup\_2018\_with\_missing\_H & 75 / 75 / 75 & 25 / 25 / 25 & 4096 & 48 / 480 / 720 & 1H & Nature \\
m4\_daily & 75 & 25 & 98 - 4096 & 14 & 1D & Econ/Fin \\
m4\_hourly & 75 & 25 & 652 / 912 & 48 & 1H & Econ/Fin \\
m4\_monthly & 75 & 25 & 49 - 493 & 18 & 1M & Econ/Fin \\
m4\_quarterly & 75 & 25 & 15 - 330 & 8 & 1Q & Econ/Fin \\
m4\_weekly & 75 & 25 & 67 - 2584 & 13 & 1W & Econ/Fin \\
m4\_yearly & 75 & 25 & 9 - 67 & 6 & 1Y & Econ/Fin \\
restaurant & 75 & 25 & 34 - 418 & 30 & 1D & Sales \\
saugeenday\_D & 1 & 0 & 4096 & 30 & 1D & Nature \\
saugeenday\_M & 1 & 0 & 684 & 12 & 1M & Nature \\
saugeenday\_W & 1 & 0 & 3223 & 8 & 1W & Nature \\
solar\_10T & 75 / 75 / 75 & 25 / 25 / 25 & 4096 & 48 / 480 / 720 & 10min & Energy \\
solar\_H & 75 / 75 / 75 & 25 / 25 / 25 & 4096 & 48 / 480 / 720 & 1H & Energy \\
solar\_D & 75 & 25 & 275 & 30 & 1D & Energy \\
solar\_W & 75 & 25 & 36 & 8 & 1W & Energy \\
temperature\_rain\_with\_missing & 75 & 25 & 605 & 30 & 1D & Nature \\
us\_births\_D & 1 & 0 & 4096 & 30 & 1D & Healthcare \\
us\_births\_M & 1 & 0 & 204 & 12 & 1M & Healthcare \\
us\_births\_W & 1 & 0 & 923 & 8 & 1W & Healthcare \\
\midrule
\textbf{Total} & \textbf{4,039} & \textbf{1,333} & & & & \\
\bottomrule
\end{tabular}
}
\end{table*}

\end{document}